\documentclass[letterpaper]{article} 
\usepackage[preprint]{aaai2027}  
\usepackage[hyphens]{url}  
\usepackage{graphicx} 
\usepackage{natbib}  
\usepackage{caption} 
\usepackage{amsmath,amssymb,amsthm,mathtools}
\usepackage{booktabs}
\usepackage{multirow}
\newtheorem{theorem}{Theorem}
\newtheorem{proposition}{Proposition}
\newtheorem{lemma}{Lemma}
\newtheorem{corollary}{Corollary}

\newcommand{\D}{\mathbb{D}}
\newcommand{\E}{\mathbb{E}}
\newcommand{\Hardy}{H^2}
\newcommand{\ip}[2]{\left\langle #1,\, #2 \right\rangle}
\newcommand{\effrank}{\operatorname{erank}}
\newcommand{\PR}{\operatorname{PR}}

\DeclareMathOperator{\spn}{span}

\title{Diagonal State Space Models Are Rational Dictionaries:
Closed-Form Orthogonalization Removes Kernel-Bank Collapse}
\author{\csname aaai@corrmultitrue\endcsname
    Xiao Liu\textsuperscript{\rm 1,2},
    Jiaxiang Liu\textsuperscript{\rm 2},
    Junbin Gao\textsuperscript{\rm 3},
    Yujie Wu\textsuperscript{\rm 4},\\
    Changshuo Wang\textsuperscript{\rm 5},
    Prayag Tiwari\textsuperscript{\rm 6},
    Liming Zhang\textsuperscript{\rm 1}\corresponding,
    Mingkun Xu\textsuperscript{\rm 2}\corresponding
}
\affiliations{
    \textsuperscript{\rm 1}University of Macau, Macau SAR, China\quad
    \textsuperscript{\rm 2}Guangdong Institute of Intelligence Science and Technology, Zhuhai, China\\
    \textsuperscript{\rm 3}The University of Sydney, Sydney, Australia\quad
    \textsuperscript{\rm 4}The Hong Kong Polytechnic University, Hong Kong SAR, China\\
    \textsuperscript{\rm 5}University College London, London, UK\quad
    \textsuperscript{\rm 6}Halmstad University, Halmstad, Sweden
}

\begin{document}
\maketitle

\begin{abstract}
A diagonal state space model (SSM) builds its convolution
kernel from damped complex exponentials. Under the
generating-function isometry, we show each normalized
mode is exactly a Szeg\H{o} reproducing kernel of the Hardy
space $H^2(\mathbb D)$, so the kernel bank is
a rational dictionary. This exposes \emph{kernel-bank collapse}: under an
entropy-based effective rank, a ring-initialized $64$-mode
bank has Gram effective rank about five, and the effective-rank
fraction decreases as the state size grows.
Training does not reliably repair this geometry, and the
instantaneous pole banks of released Mamba-1 checkpoints have
only $9$--$12\%$ effective rank under this diagnostic. The Gram
spectrum, together with the target projection, predicts
finite-budget error for fixed-pole linear readouts.
We propose TM-SSM, which constructs the
Takenaka--Malmquist (TM) orthonormal system from the same
ordered poles and their multiplicities. For distinct poles it
is an exact basis change within the raw Szeg\H{o} span; at
repeated poles it gives the canonical generalized-kernel
continuation. TM-SSM adds no learned parameters, is
differentiable in the poles, is exactly orthonormal in the
infinite-horizon $H^2(\mathbb D)$ sense, and admits a stable
$O(N)$ recurrence.
On controlled identification it reduces normalized root-mean-square
error from $0.763$ to about $0.001$. Across image, speech, text, and time-series benchmarks,
TM-SSM reduces initialization sensitivity and complements
optimizer preconditioning, though the repair is
regime-dependent and can remove useful regularization on
data-limited tasks. A two-run screening heuristic matches six
non-abstaining cases used during its development, but only one
of two subsequently tested tasks.
\end{abstract}

\begin{links}
\link{Code}{https://github.com/xiaoyaoyou9/TM-SSM}
\end{links}
\noindent\textit{Extended version of the AAAI 2027 paper, including technical appendices.}

\section{Introduction}
\label{sec:intro}

State space models (SSMs) have become central architectures
for long-sequence learning, training as parallel convolutions
and deploying as constant-memory recurrences
\citep{gu2021efficiently,gu2024mamba}. Their diagonal variants,
including S4D \citep{gu2022parameterization}, S5
\citep{smith2023simplified}, and LRU \citep{orvieto2023resurrecting},
represent memory through $N$ first-order recurrent modes.
Each contributes a damped, oscillatory impulse response, so
the state size $N$ is intended to control recurrent capacity.

\begin{figure*}[t]
\centering
\includegraphics[width=0.96\textwidth]
{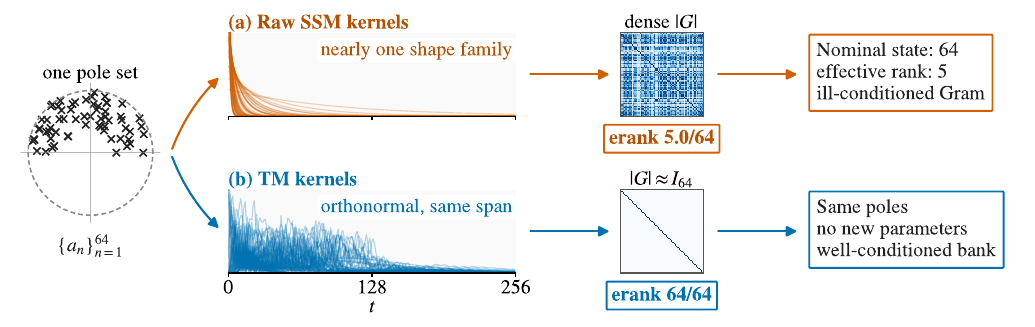}
\caption{Kernel-bank collapse and closed-form repair.
(a) A ring-initialized $64$-mode raw bank has effective rank
$5.0/64$. (b) For the distinct-pole draw shown, the
Takenaka--Malmquist construction uses the same ordered poles,
adds no learned parameters, preserves the rational span, and
yields $G_{\mathrm{TM}}=I_{64}$ in $H^2(\mathbb D)$; the panels
show the $L=256$ window.}
\label{fig:concept}
\end{figure*}

This control is often ineffective
(Figure~\ref{fig:concept}a). Under standard initializations,
many modes are nearly parallel: a ring-initialized
$N=64$ bank provides only about five effective directions.
The deficit is present at initialization, is not reliably
repaired by pole training, and can remain nearly unchanged
as $N$ grows from $64$ to $1024$. Released Mamba-1
checkpoints show the same geometry, with only
$9$--$12\%$ instantaneous kernel-bank effective rank under
our diagnostic. We call this \emph{kernel-bank collapse}:
the pole-induced parameterization is highly anisotropic,
although for distinct poles its algebraic span is unchanged.

The collapse has an exact geometric explanation. Mapping an
impulse response to its generating function is an isometry
with $H^2(\mathbb D)$. Under this map, each normalized
diagonal mode is exactly a Szeg\H{o} kernel
(Theorem~\ref{thm:equivalence}), and the bank becomes a
rational dictionary. Nearby poles generate nearly collinear
atoms, while small-radius poles approach the same
short-memory direction. The Gram spectrum therefore
measures bank diversity before any data or forward pass and,
together with a finite training budget, yields an
optimization-accessible capacity that predicts failure on
targets already in the bank's span.

This viewpoint also supplies the repair. TM-SSM constructs
the Takenaka--Malmquist system
\citep{takenaka1925orthogonal,malmquist1925determination} from the same ordered
poles. It is an orthonormal basis change for distinct poles
and a multiplicity-aware confluent continuation at repeated
poles \citep{qian2020sparse}. The construction adds no
learned parameters, remains differentiable, and supports
stable $O(N)$ streaming. The TM construction itself is
classical; our contribution is its identification with
diagonal SSM kernel banks and the optimization theory,
differentiable realization, deployment path, and empirical
framework that follow.

The resulting distinction is between nominal and accessible
capacity. In the controlled linear-readout regime, Gram-based
predictions match the measured residual curves across eleven
bank variants. TM reduces a full-rank identification residual
from $0.763$ to about $0.001$ NRMSE and recovers $30$ of $32$ delays,
versus $8$ for the collapsed raw ring bank. Across four
modalities it reduces initialization sensitivity and adds
gains on top of optimizer preconditioning. The benefit is
regime-dependent: collapse can regularize data-limited tasks,
and a two-run screening heuristic matches the direction in all
six development cases and in one of two new tasks.

\paragraph{Contributions.}
\begin{enumerate}

\item \emph{Identification and diagnosis.}
We identify diagonal SSM modes exactly with Szeg\H{o}
kernels and introduce a data-independent Gram diagnostic of
kernel-bank collapse, observed at initialization, after
training, at increasing state size, and in Mamba-1
checkpoints
(Theorem~\ref{thm:equivalence};
Section~\ref{sec:finding}).

\item \emph{Predictive theory.}
The Gram spectrum and training budget yield an
optimization-accessible capacity. In controlled linear-readout
experiments, its residual predictions agree with measurements
across eleven bank variants, with a mean NRMSE difference
below $0.002$
(Sections~\ref{sec:why} and~\ref{sec:staircase}).

\item \emph{Closed-form repair and validation.}
TM-SSM orthonormalizes the multiplicity-aware rational
system on the same ordered poles, adds no learned parameters,
and supports differentiable, stable $O(N)$ deployment.
Matched experiments separate conditioning from span
limitations, demonstrate complementarity with optimizer
preconditioning, and assess a two-run screening heuristic
(Sections~\ref{sec:cure}--\ref{sec:bench}).

\end{enumerate}

\section{Related Work}
\label{sec:related}

\paragraph{State space models and state utilization.}
Modern SSMs evolved from S4 \citep{gu2021efficiently} and diagonal
variants \citep{gu2022parameterization,smith2023simplified}, through directly
trained poles \citep{orvieto2023resurrecting}, to selective models
\citep{gu2024mamba,dao2024transformers,lahoti2026mamba} and direct
rational parameterizations
\citep{parnichkun2024state,massaroli2023laughing}.
State under-utilization has been examined through
$H_\infty$ analysis, pruning, and effective state-size
\citep{solozabal2026uncovering,gwak2024layer,parnichkun2025quantifying}, but these
measure realized, data-dependent state use. Our Gram
diagnostic acts upstream on the pole-induced bank alone.
Generalized HiPPO projections \citep{gu2023hippo} explain SSMs
through orthogonal history bases; StableSSM \citep{wang2024stablessm}
improves memory learning through stable reparameterization.
Our intervention instead keeps the poles fixed and changes
the coordinates of their rational dictionary.

\paragraph{Repairs and rational orthogonal systems.}
Pole placement \citep{gu2020hippo,gu2022parameterization,bar2026revisiting}
improves initial geometry, normalization fixes atom lengths
\citep{orvieto2023resurrecting}, and optimizer preconditioning changes
updates without changing the basis
\citep{jordan2024muon,liu2025muon}. Fixed-basis
methods, including LMU/HiPPO
\citep{voelker2019legendre,gu2020hippo}, SaFARi
\citep{babaei2025safari}, and spectral SSMs
\citep{agarwal2023spectral}, replace or constrain the
pole-induced dictionary rather than orthonormalize the
rational system defined by the same poles.

TM systems are classical orthonormal
rational systems with prescribed ordered poles
\citep{takenaka1925orthogonal,malmquist1925determination}, used in system
identification \citep{van2000modelling}. Adaptive Fourier decomposition (AFD)
selects poles from data \citep{qian2011algorithm}, while generalized reproducing
kernels handle multiplicities
\citep[Theorem~3.8]{qian2020sparse}. \citet{cheng2024deep} use stochastic AFD as a fixed
feature extractor, and Adaptive Mamba Neural Operators
\citep{song2026adaptive} build TM systems as reproducing
kernels for partial differential equations. Both
build a rational system for a new architecture; we instead
recondition the bank a diagonal SSM already has, on its own
ordered poles and multiplicities. The collapse diagnosis and
this repair are, to our knowledge, new. Further comparisons
are given in the appendices.

Beyond sequence models, Modest-Align studies data-efficient
vision-language alignment using random perturbation and
embedding smoothing \citep{liu2025modest}.

\section{Method}
\label{sec:method}

Our method first identifies the geometry of diagonal SSM
banks (Sections~\ref{sec:prelim}--\ref{sec:why}) and then
repairs it in closed form (Section~\ref{sec:cure}).

\subsection{Diagonal SSMs as Rational Dictionaries}
\label{sec:prelim}

A diagonal SSM evolves as
\begin{equation}
x_t=\Lambda x_{t-1}+Bu_t,
\qquad
y_t=2\operatorname{Re}(Cx_t)+Du_t,
\end{equation}
where
$\Lambda=\operatorname{diag}(\lambda_1,\ldots,\lambda_N)$
and $|\lambda_n|<1$. Absorbing the input weights into the
readout, its complex convolution kernel is
\begin{equation}
K_{\mathbb C}[t]
=
\sum_{n=1}^{N}c_n\phi_{\lambda_n}[t],
\qquad
\phi_{\lambda}[t]
=
\sqrt{1-|\lambda|^2}\lambda^t .
\label{eq:ssm-kernel}
\end{equation}
The real kernel is $2\operatorname{Re}K_{\mathbb C}$.
The normalization gives each mode unit $\ell^2$ norm
\citep{orvieto2023resurrecting}. Our analysis concerns the underlying
complex linear time-invariant (LTI) bank; selective models are evaluated through
instantaneous banks in Section~\ref{sec:finding}.

Map a square-summable sequence to its generating function
$\sum_{t\geq0}k[t]z^t$. This is an isometry from
$\ell^2(\mathbb N_0)$ to $H^2(\mathbb D)$. We use inner
products conjugate-linear in the first argument. The
normalized Szeg\H{o} kernel is
\begin{equation}
e_a(z)
=
\frac{\sqrt{1-|a|^2}}{1-\bar a z}
=
\sum_{t\geq0}
\sqrt{1-|a|^2}\,\bar a^{\,t}z^t .
\label{eq:szego}
\end{equation}

\begin{theorem}[SSM--Szeg\H{o} equivalence]
\label{thm:equivalence}
For $a=\bar\lambda$, the coefficients of $e_a$ equal the
normalized mode $\phi_\lambda$ in
\eqref{eq:ssm-kernel}. Hence the complex kernel bank of a
diagonal SSM is the Szeg\H{o} dictionary
$\{e_{a_n}\}_{n=1}^N$, and $K_{\mathbb C}$ lies in its
rational span.
\end{theorem}

Real kernels follow by conjugate pairing or taking real
parts. The proof is immediate from \eqref{eq:szego} and
Parseval.

Let
$G_{nm}=\langle e_{a_n},e_{a_m}\rangle$.
For coefficients $c$,
$\|\sum_n c_ne_{a_n}\|^2=c^*Gc$.
We summarize the spectral spread by
\begin{equation}
\operatorname{erank}(G)
=
\exp\!\left(-\sum_i p_i\log p_i\right),
\qquad
p_i=\frac{\sigma_i}{\sum_j\sigma_j},
\label{eq:erank}
\end{equation}
where $\sigma_i$ are the eigenvalues of $G$
\citep{roy2007effective}. It equals $N$ for an orthonormal
bank and requires no data or forward pass.

\subsection{Collapse and Accessible Capacity}
\label{sec:why}

\begin{lemma}[Szeg\H{o} inner product]
\label{lem:szego}
For $a,b\in\mathbb D$,
\begin{equation}
\langle e_a,e_b\rangle
=
\frac{\sqrt{(1-|a|^2)(1-|b|^2)}}{1-a\bar b}.
\label{eq:szego-inner}
\end{equation}
\end{lemma}

Thus nearby poles produce nearly parallel atoms. Small-radius
poles also approach the same short-memory kernel, regardless
of phase. Normalization fixes atom lengths but not these
correlations.

\begin{proposition}[Large-bank collapse]
\label{prop:largeN}
Let poles be drawn independently from a fixed distribution
supported on $\{|a|\leq r_{\max}<1\}$ and define
\[
\operatorname{PR}(G)
=
\frac{(\operatorname{tr}G)^2}{\|G\|_F^2}.
\]
Then, almost surely,
\[
\operatorname{PR}(G)\rightarrow\frac{1}{c},
\qquad
c=\mathbb E_{a,b}|\langle e_a,e_b\rangle|^2>0,
\]
and therefore
$\operatorname{PR}(G)/N\rightarrow0$.
\end{proposition}

The proof is a strong law for the pairwise U-statistic
(appendices). Participation ratio is used for analysis;
it closely tracks effective rank empirically.

\begin{proposition}[Optimization-accessible capacity]
\label{prop:capacity}
Fix the poles and a linear readout, and let $H$ be the
Hessian of its quadratic training loss. For a real output
$2\operatorname{Re}(\Phi c)$ and loss
$\tfrac12\|D\theta-y\|^2$, use
$D=2[\operatorname{Re}\Phi,-\operatorname{Im}\Phi]$,
$\theta=(\operatorname{Re}c,\operatorname{Im}c)$ and $H=D^\top D$,
with the loss normalization included. For complex-valued
approximation in $H^2$, the corresponding coefficient operator
is $G$. If $\lambda_i$ are the eigenvalues of $H$ and
$0<\eta<2/\lambda_{\max}(H)$, each parameter-error component
contracts by $(1-\eta\lambda_i)^T$. For $0<\delta<1$, define
\begin{equation}
k_{\mathrm{acc}}(\eta,T;\delta)
=
\#\left\{i:
|1-\eta\lambda_i|^T\leq\delta\right\}.
\label{eq:accessible}
\end{equation}
Zero eigenvalues never qualify. If $H=I$, every direction
qualifies exactly when $|1-\eta|^T\leq\delta$.
\end{proposition}

The count measures per-direction relative error contraction,
not representational dimension. Complete residual predictions
also use target projections. Deep-model results are empirical;
the fixed-pole predictions are tested in
Section~\ref{sec:staircase}.

Equation~\eqref{eq:szego-inner} also explains why existing
repairs are incomplete. Placement reduces but cannot remove
raw-atom correlations; normalization changes only the
diagonal of $G$; QR is formed from the raw atom matrix, so
its computation inherits $\kappa(G)^{1/2}$ and it becomes
rank deficient at exact
duplication; optimizer preconditioning changes updates but
not the basis; and fixed orthogonal filters generally change
the pole-defined span. The missing object is an orthonormal
rational system on the same ordered poles and multiplicities.

\begin{figure*}[t]
\centering
\includegraphics[width=0.92\textwidth]
{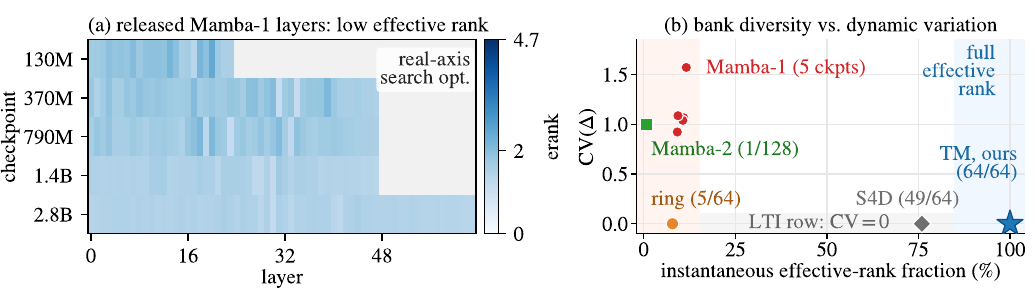}
\caption{Kernel-bank collapse in released checkpoints.
(a)~Instantaneous kernel-bank effective rank for every layer of the
five released Mamba-1 checkpoints on natural text: values stay near
$1.2$--$2.4$ out of $16$, below a numerical real-pole
placement benchmark. (b)~Two measured axes: the effective-rank fraction of the instantaneous kernel bank
(horizontal) and the token-to-token variation of the dynamics,
measured by the coefficient of variation $\mathrm{CV}(\Delta)$
(vertical; zero for time-invariant models). Selectivity moves a model
upward while its bank stays collapsed, whereas TM moves the
time-invariant bank to full rank without moving the poles.}
\label{fig:mamba-collapse}
\end{figure*}

\subsection{The Repair: TM-SSM}
\label{sec:cure}

For ordered poles $(a_1,\ldots,a_N)\in\mathbb D^N$,
repetitions allowed, define
\begin{equation}
B_n(z)
=
\frac{\sqrt{1-|a_n|^2}}{1-\bar a_nz}
\prod_{k=1}^{n-1}
\frac{z-a_k}{1-\bar a_kz}.
\label{eq:tm}
\end{equation}
Each Blaschke factor has unit boundary magnitude and changes
phase without changing the magnitude response of the current
atom. The prefix-space relation follows from
Theorem~\ref{thm:tm}, not from this magnitude property alone.

TM-SSM uses the coefficient sequences $b_n[t]$ of
$\{B_n\}$:
\begin{equation}
K_{\mathrm{TM},\mathbb C}[t]
=
\sum_{n=1}^{N}c_nb_n[t].
\label{eq:tm-kernel}
\end{equation}
The poles may be trained, frozen, or selected externally.

For repeated poles, let $r_m$ be the number of occurrences
of $a_m$ in $(a_1,\ldots,a_m)$ and define
\begin{equation}
k_a(z)=\frac{1}{1-\bar az},
\qquad
\widetilde{k}_m(z)
=
\left.
\frac{\partial^{r_m-1}}
     {\partial\bar a^{\,r_m-1}}
k_a(z)
\right|_{a=a_m}.
\label{eq:confluent}
\end{equation}

\begin{theorem}[TM orthonormality with multiplicities]
\label{thm:tm}
For every ordered pole sequence, $\{B_n\}_{n=1}^N$ is
orthonormal in $H^2(\mathbb D)$ and, for every $m$,
\begin{equation}
\operatorname{span}\{B_1,\ldots,B_m\}
=
\operatorname{span}
\{\widetilde{k}_1,\ldots,\widetilde{k}_m\}.
\label{eq:tm-span}
\end{equation}
Up to unimodular factors, the TM prefix is the ordered
Gram--Schmidt orthonormalization of these generalized
reproducing kernels.
\end{theorem}

The distinct-pole construction is classical
\citep{takenaka1925orthogonal,malmquist1925determination}; the multiplicity-aware
statement and constructive proof are given by
\citet[Theorem~3.8 and Appendix~A1]{qian2020sparse}.
Our contribution is its identification with diagonal SSM
banks and the optimization, differentiable-realization,
deployment, and empirical consequences.

For distinct poles, \eqref{eq:tm-span} is the raw
Szeg\H{o} span, so TM-SSM is an exact change of coordinates.
At repeated poles, duplicate raw atoms are rank deficient;
TM instead introduces the derivative directions associated
with pole multiplicity. This is a canonical confluent
continuation, not a basis change among duplicate atoms.

\begin{corollary}
\label{cor:tmgram}
For every ordered pole sequence, the complex infinite-horizon Gram
matrix is
\[
G_{\mathrm{TM}}=I_N.
\]
Hence its condition number is one and its effective rank is
$N$. This is not an identity-Hessian claim for real outputs.
\end{corollary}

For finite sequence length, coefficient truncation and
fast Fourier transform (FFT) aliasing perturb the identity. We use an
$M=4L$ grid; the measured maximum Gram-entry error is
$4.1\times10^{-7}$ ($M=4096$, $N=32$ ring
poles). The positive-semidefinite tail bound, grid-truncation
result, and further measurements are given in the appendices.

\paragraph{Differentiable construction.}
On an $M$-point FFT grid, all TM functions are generated by
\[
P_0=1,\qquad
B_n=e_{a_n}P_{n-1},\qquad
P_n=P_{n-1}\frac{z-a_n}{1-\bar a_nz}.
\]
This costs $O(NM)$ plus the FFT, adds at most $7\%$
measured training overhead, and never forms or factors $G$.
Its fp32 pole gradients agree with fp64 to approximately
$10^{-6}$ over the measured conditioning range; a reference
implementation and detailed QR comparisons are in the
extended version.

\begin{figure*}[t]
\centering
\includegraphics[width=0.92\textwidth]{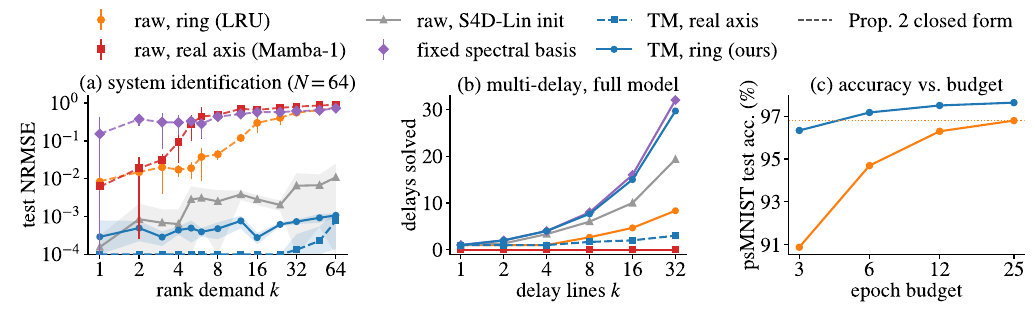}
\caption{Controlled prediction and downstream tests.
(a)~Controlled system identification: markers are
measured residuals (three seeds); dashed curves are the residual
predicted by Proposition~\ref{prop:capacity} from the real-design spectrum and target projection
\emph{before training}, not fitted to the measurements. Raw banks rise
to $0.76$--$0.90$ at $k=64$, TM on the same poles stays near
$10^{-3}$, and the fixed spectral basis is well conditioned but does
not contain the targets. (b)~Multi-delay memory with the full
nonlinear model: solved-delay counts repeat the pattern (dotted
diagonal marks all $k$ solved). (c)~psMNIST under an epoch budget: TM
leads the raw ring bank by $5.5$ points at three epochs and passes its
$25$-epoch accuracy (dotted line) by epoch six.}
\label{fig:capacity}
\end{figure*}

\paragraph{Stable streaming realization.}
For distinct poles, there is an invertible upper-triangular
matrix $R$ satisfying
\[
\mathbf e(z)=R^\top\mathbf B(z),
\]
so a TM readout is algebraically equivalent to an ordinary
diagonal SSM with readout $CR^{-\top}$. Conversion becomes
numerically unstable when $\kappa(R)=\kappa(G)^{1/2}$ is large.

For any ordered poles, including repetitions,
\eqref{eq:tm} also admits a cascade of first-order all-pass
sections with one tap per stage. It uses $2N$ complex states
and $O(N)$ work per step, with no Gram factorization or
triangular solve. On ring-initialized checkpoints, the fp32 cascade
matches the fp64 kernels within $3.2\times10^{-7}$, and on all
tested checkpoints a convolution proxy of the cascade preserves
training-time accuracy (details in the appendices).

\paragraph{Scope of pole placement.}
Under the stationary random-phase model of the extended
version, expected capture is independent of pole angle and the
optimal shared subspace is Fourier. In that regime, random poles
combined with orthogonalization are a reasonable default;
data-adaptive placement remains useful for phase-coherent
resonances.

\section{Experiments}
\label{sec:exp}

We organize the evidence around four questions:
(1)~Does kernel-bank collapse occur in trained and
pretrained models?
(2)~Does the accessible-capacity theory predict controlled
failure?
(3)~How does TM compare with alternative remedies?
(4)~When does de-collapsing improve downstream
performance?

Unless stated otherwise, matched comparisons use the same
architecture, state size, pole initialization, epochs,
and random seed; only the kernel basis is changed from the
raw Szeg\H{o} bank to the TM bank constructed from the same
ordered poles. Full protocols and additional results are
reported in the appendices.

\subsection{Kernel-Bank Collapse in Practice}
\label{sec:finding}

\paragraph{Collapse is set early and persists through training.}
A ring-initialized bank with $N=64$ has
$\operatorname{erank}(G)\approx5$ before training.
Across our downstream benchmarks, its first-layer
finite-window effective rank remains between $5.6$ and
$12.8$ after training, whereas the S4D-Lin placement starts
near $49$. Increasing the pole learning rate over a
$16\times$ range does not repair the geometry: final ranks
remain between $5$ and $13$ on psMNIST and sCIFAR, while
the most aggressive setting reduces accuracy. The trained raw
model moves its poles farther than TM and often clusters them
more tightly, indicating that optimization attempts to
compensate for the geometry without removing it.

Collapse also worsens with nominal state size. For the ring
initialization,
$\operatorname{erank}(G)$ remains near five from
$N=64$ to $N=1024$, so the effective-rank fraction approaches
zero. S4D-Lin placement is substantially better, but its
effective-rank fraction decreases from approximately $0.76$ to
$0.25$ over the same range. The ring trend instantiates
Proposition~\ref{prop:largeN}; the S4D-Lin grid fixes phases
deterministically and so lies outside its independence
hypothesis, and we report that curve as measurement. Full
scaling curves are in the appendices.

\begin{table*}[!t]
\centering
{\small
\setlength{\tabcolsep}{4.5pt}
\begin{tabular}{llrrrr}
\toprule
Method & Class
& Recovery
& Delays
& psMNIST
& sCIFAR \\
\midrule
Szeg\H{o}, ring \citep{orvieto2023resurrecting}
& raw bank
& 23.7 & 25.9 & $96.6\pm0.4$ & $82.3\pm1.7$ \\

Szeg\H{o}, real axis \citep{gu2024mamba}
& raw bank
& 9.7 & 0.0 & $94.5\pm0.3$ & $73.6\pm0.8^{\ddagger}$ \\

Szeg\H{o}, S4D-Lin \citep{gu2022parameterization}
& placement
& 98.9 & 60.3 & $\mathbf{97.7}\pm0.1$ & $85.5\pm0.5$ \\

Szeg\H{o}, S4D-DFouT \citep{solozabal2026uncovering}
& placement
& 32.0 & 35.3 & $96.3\pm0.1$ & $76.3\pm0.7^{\ddagger}$ \\

QR, fp32
& numerical orth.
& 75.4 & 70.9 & $97.5\pm0.0$ & $84.6\pm1.6$ \\

QR, fp64
& numerical orth.
& 99.6 & 88.4 & $97.6\pm0.3$ & $85.3\pm0.7$ \\

Muon, raw bank
\citep{jordan2024muon,liu2025muon}
& optimizer
& -- & -- & $97.4\pm0.2$ & $86.6\pm0.3$ \\

Inverse-Gram preconditioning
& optimizer
& -- & -- & $96.8\pm0.5$ & $82.0\pm0.2$ \\

Spectral filters \citep{agarwal2023spectral}
& fixed basis
& 26.6 & \textbf{100.0} & $\mathbf{97.7}\pm0.1$ & $80.0\pm0.3$ \\

TM
& closed form
& \textbf{99.9} & 92.8 & $97.5\pm0.1$ & $86.1\pm1.0$ \\

TM+Muon
& closed form+opt.
& -- & -- & $\mathbf{97.7}\pm0.1$ & $\mathbf{87.6}\pm0.4$ \\
\bottomrule
\end{tabular}
}
\caption{Matched comparison of remedy classes.
Recovery is defined by \eqref{eq:recovery}; Delays is the
percentage of 32 delays solved. Classification results are
test accuracy (mean$\pm$std): five seeds, except three for
QR, inverse-Gram, and sCIFAR spectral filters.
Optimizer-only rows do not alter the basis and therefore have
no controlled-probe entries. Best per column in bold, ties
jointly. $\ddagger$ denotes the 40-epoch sCIFAR protocol.}
\label{tab:remedies}
\end{table*}

\begin{table*}[!t]
\centering
{\small
\setlength{\tabcolsep}{2.9pt}
\begin{tabular}{lrrrrr}
\toprule
Method
& sMNIST
& psMNIST
& sCIFAR
& SC35
& IMDB$^\dagger$ \\
\midrule
Szeg\H{o}, ring
& $99.34\pm0.06$
& $96.56\pm0.35$
& $82.30\pm1.70$
& $86.18\pm2.67$
& $\mathbf{86.59}\pm0.54$ \\

TM, ring
& $\mathbf{99.44}\pm0.04$
& $\mathbf{97.54}\pm0.11$
& $\mathbf{86.12}\pm1.01$
& $\mathbf{91.15}\pm2.19$
& $75.31\pm2.12$ \\
\addlinespace[2pt]
Szeg\H{o}, S4D-Lin
& $99.48\pm0.05$
& $97.65\pm0.07$
& $85.45\pm0.49$
& $93.19\pm0.42$
& $\mathbf{82.16}\pm1.25$ \\

TM, S4D-Lin
& $99.46\pm0.04$
& $97.72\pm0.14$
& $85.41\pm1.09$
& $93.04\pm0.56$
& $78.68\pm2.83$ \\
\midrule
$\operatorname{erank}$, Szeg\H{o}
& $6.5/48.6$
& $6.0/47.3$
& $12.8/49.8$
& $6.7/48.4$
& $5.6/49.3$ \\

$\operatorname{erank}$, TM
& $64.0/61.5$
& $64.0/62.9$
& $64.0/61.3$
& $64.0/62.8$
& $64.0/62.5$ \\
\midrule
Paired $\Delta$, ring
& $+0.10\ [ +0.03,+0.17 ]$
& $+0.98\ [ +0.66,+1.34 ]$
& $+3.82\ [ +2.66,+5.16 ]$
& $+4.97\ [ +4.10,+5.83 ]$
& $-11.28\ [ -13.0,-9.2 ]$ \\
\bottomrule
\end{tabular}
}
\caption{Matched-$N$ benchmark results.
Test accuracy in percent (mean$\pm$std; five seeds). Rows are
grouped by pole set; within a group the better entry is bolded
only when the gap exceeds one seed standard deviation.
Effective ranks are measured on the first-layer finite-window
Gram matrix and are reported as ring/S4D-Lin.
The final row gives the paired TM effect at fixed ring poles
with a 95\% bootstrap confidence interval.
$\dagger$ marks the data-limited IMDB setting at
$N=64$; validation-based order selection chooses $N=4$ for
both bases, where their test accuracies are statistically
indistinguishable.}
\label{tab:benchmarks}
\end{table*}

\paragraph{Released Mamba-1 checkpoints.}
Selective models do not have one global LTI kernel bank.
We therefore measure three pole-based proxies for the five
released Mamba-1 checkpoints from 130M to 2.8B parameters:
(i)~a static bank at the input-independent working point;
(ii)~the instantaneous bank induced by each token-dependent
step size; and
(iii)~a union bank over quantiles of the empirical step-size
distribution, used as a sampled diagnostic of diversity
across step sizes. Protocols are given in the
extended version.

The three measurements agree. Out of $16$ states per
channel, the per-model means are $1.49$--$1.75$ for the
static bank, $1.46$--$1.85$ for the instantaneous bank, and
$1.80$--$2.30$ for the union bank. Thus the instantaneous
kernel banks of the released checkpoints have only
$9$--$12\%$ effective-rank fraction under our diagnostic;
the sampled union reaches effective rank $2.30$
(Figure~\ref{fig:mamba-collapse}). The result is nearly
uniform across layers and becomes slightly more severe with
model scale.

The restriction is geometric. Mamba-1 uses real state
parameters, so every instantaneous pole has the form
$\lambda=\exp(\Delta A)\in(0,1)$ and has zero phase.
Numerically maximizing effective rank over placements of
$16$ real poles attains $4.67/16$ in our search; this is
an observed optimum, not a bound over all placements.
Complex poles provide phase diversity, whereas TM restores
orthogonality without moving the poles.

\paragraph{Selectivity and kernel diversity are distinct.}
Mamba-2 illustrates a second route: its transition is scalar
within each head, so the instantaneous per-head LTI bank has
effective rank one while token-dependent dynamics remain
active. Figure~\ref{fig:mamba-collapse} therefore separates
diversity within the instantaneous bank from variation of
that bank across tokens; TM addresses the first axis and does
not replace selectivity.

\subsection{Accessible Capacity Predicts Failure}
\label{sec:staircase}

\paragraph{Matched setup.}
We compare raw Szeg\H{o} and TM banks under matched pole
sets. The principal configurations are ring poles
($|\lambda|^2$ uniform on $[0.4^2,0.99^2]$, phase uniform on
$[0,\pi)$), real-axis
poles, and S4D-Lin poles. Downstream models use the same
causal SSM backbone, optimizer, training budget, and state
size $N=64$. Blocks are pre-layer-norm SSM FFT-convolutions
with a learned skip (sCIFAR: six layers, width $384$, batch
$64$, AdamW cosine). Probes use three seeds, benchmarks five
unless noted; full protocols are in the appendices.

\paragraph{Controlled system identification.}
We first test Proposition~\ref{prop:capacity} in the regime
with fixed poles and a linear readout. A teacher system is
constructed from a random $k$-dimensional subset of the
student's own pole-defined rational space. The student
observes white-noise input--output pairs, keeps its poles
fixed, and trains only the readout. The target therefore lies
in the span of both the raw and TM banks; any residual is due
to finite-budget optimization rather than approximation
error.

Figure~\ref{fig:capacity}a varies the rank demand
$k\in\{1,\ldots,64\}$. The raw ring bank succeeds while
$k$ remains near its accessible capacity and then degrades,
leaving a test normalized root-mean-square
error (NRMSE) of $0.763$ at $k=64$. The real-axis bank
fails earlier and reaches $0.903$. TM on the same poles
remains near the numerical floor, with NRMSE approximately
$10^{-3}$ at full order.

The dashed curves use the real-design spectrum, target
projections and gradient-descent dynamics of
Proposition~\ref{prop:capacity} before training; they are not
fit to the measurements. At $k=64$, the raw-ring residual is
$0.763$ measured versus $0.763$ predicted. Across the
eleven tested bank variants, predicted and measured NRMSE
differ by less than $0.002$ on average. Training uses fresh
mini-batches, so the GD prediction approximates the corresponding
population dynamics.

\paragraph{Conditioning and span are separate failure modes.}
The fixed spectral basis has a well-conditioned Gram matrix
but does not contain the rational teacher targets, so it fails
despite having full accessible capacity. Conversely, TM on
real poles removes conditioning failure but cannot represent
oscillatory directions absent from the real-pole rational
space. These cases distinguish two independent limitations:
\emph{conditioning} determines whether an in-span direction
can be learned within budget, while \emph{span} determines
whether the direction is representable at all.

\paragraph{Nonlinear memory and finite budgets.}
The multi-delay probe removes the linear-readout
idealization. A two-layer model must reproduce its input at
$k$ distinct delays; a delay is counted as solved when its
NRMSE is below $0.5$. The raw ring bank solves
approximately $8$ of $32$ delays, the real-axis bank solves
none, and TM on ring poles solves approximately $30$
(Figure~\ref{fig:capacity}b).

The optimization-budget prediction also appears on
psMNIST. At $3$, $6$, $12$, and $25$ epochs, TM leads the raw ring bank
by $5.5$, $2.5$, $1.2$, and $0.8$ points, respectively,
and exceeds the raw bank's 25-epoch accuracy after six epochs
(Figure~\ref{fig:capacity}c; three seeds, batch $64$, test accuracy
at the best-validation checkpoint). The shrinking gap is consistent
with $k_{\mathrm{acc}}(\eta,T)$ increasing with the optimization
budget $T$.

\paragraph{Layerwise intervention.}
In an additional four-layer psMNIST test, using TM in only
one layer improves accuracy by $2.54$--$3.27$ points at
three epochs ($12/12$ paired runs positive) and
$0.11$--$0.39$ at 25 epochs ($19/20$ positive).
All layers are trained; these results provide empirical support
for the layerwise conditioning mechanism.

\subsection{Comparison with Alternative Remedies}
\label{sec:panorama}

Table~\ref{tab:remedies} compares the main remedy classes
under matched settings. For the identification probe, we
report
\begin{equation}
    \operatorname{Recovery}
    =
    100\bigl(1-\operatorname{NRMSE}\bigr).
    \label{eq:recovery}
\end{equation}
For the multi-delay probe, \emph{Delays} is the percentage of
the 32 delays whose NRMSE is below $0.5$.

\paragraph{Pole placement and normalization.}
S4D-Lin substantially improves the raw bank, confirming that
placement matters when no geometric repair is present.
However, it remains below TM on the hardest identification
targets. The S4D-DFouT placement~\citep{solozabal2026uncovering},
a diagonal initialization on the discrete Fourier domain, also
remains nonorthogonal and collapses as the order grows. These results
are consistent with Lemma~\ref{lem:szego}: spreading poles
can reduce pairwise correlation but cannot make distinct raw
Szeg\H{o} atoms orthogonal.

\paragraph{Numerical orthogonalization.}
QR confirms that orthogonalization is the relevant
mechanism. In float64 it approaches TM on controlled
identification, but float32 loses accuracy on the most
ill-conditioned targets and differentiation through QR
becomes unstable when poles migrate. At exact pole
duplication, the raw atom matrix is rank deficient, whereas
the multiplicity-aware TM construction remains well defined.
Detailed conditioning and gradient comparisons are reported
in the appendices.

\paragraph{Optimizer preconditioning.}
Muon improves downstream accuracy while leaving the raw
kernel-bank rank near five. TM therefore remains
complementary rather than redundant: relative to Muon alone,
TM+Muon adds $0.29$ points on psMNIST and $1.00$ point on
sCIFAR, with paired confidence intervals excluding zero.
Direct inverse-Gram preconditioning is numerically unstable
for severely collapsed banks; the best regularized variant
does not improve on the standard optimizer.

\paragraph{Fixed orthogonal bases.}
The spectral basis has nearly ideal conditioning and solves
all tested delays, but performs poorly on the
rational identification targets and trails TM by about six
points on sCIFAR: good conditioning with the wrong span, the
mirror image of the raw bank. TM is orthonormal within the
pole-defined rational system itself.

\subsection{Benchmarks and a Screening Heuristic}
\label{sec:bench}

\paragraph{Robustness to pole initialization.}
Table~\ref{tab:benchmarks} compares ring and S4D-Lin poles
on sequential image, speech, and text tasks. Without TM,
changing the initialization alters test accuracy by
$1.1$ points on psMNIST, $3.2$ on sCIFAR, and $7.0$ on
SC35. With TM, the same comparisons become substantially
smaller and generally lie within seed variation.

The finite-window TM effective ranks range from
approximately $61$ to $64$, consistent with the truncation
analysis in the appendices; the infinite-horizon TM Gram
remains exactly $I_N$ in $H^2(\mathbb D)$. A representative
psMNIST check finds minimum pole separations of $0.013$ raw and
$0.022$ TM; these distinct-pole comparisons preserve the rational span. Across five pole
placements on psMNIST, the raw bank spans an effective-rank
range from $2$ to $47$ and an accuracy range of $6.8$
points, whereas TM remains near full finite-window rank and
within about $0.5$ accuracy points. Thus orthogonalization removes
most of the practical dependence on pole initialization
without requiring the poles to be frozen.

\paragraph{State size and model selection.}
TM accuracy can improve with $N$ on perception tasks even
as raw-bank effective rank saturates. Conversely, at $N=64$
it hurts data-limited IMDB and enwik8, consistent with
removing implicit regularization. Validation selection on
IMDB chooses $N=4$ for both bases, yielding statistically
indistinguishable test accuracy. Validation selection can
therefore favor smaller $N$ even with an orthonormal bank.

\paragraph{Two-run screening heuristic.}
We chose the threshold and abstention gate during development.
Let $m$ denote a validation
metric oriented so that larger is better, and define
\begin{equation}
    \Delta_{\mathrm{val}}
    =
    m_{\mathrm{raw}}(N)
    -
    m_{\mathrm{raw}}(N_{\mathrm{lo}}).
    \label{eq:probe}
\end{equation}
We use $N_{\mathrm{lo}}=N/8$, except $N/2$ for sCIFAR,
SC35 and enwik8. For enwik8, we use
$m=-100\times\mathrm{bpb}$ in bits per byte (bpb) so that the sign convention is
unchanged. Let $s_\Delta$ be the seed standard error and set
$\epsilon=0.5$ in accuracy points (or the sign-aligned bpb units above). The rule abstains if $|\Delta_{\mathrm{val}}|\le2s_\Delta$;
otherwise it predicts helps above $+\epsilon$, hurts below
$-\epsilon$, and neutral in between.

At application time the rule uses raw-bank validation only.
It matches six development-set calls and abstains on seven
UEA tasks (full table in the appendices). These development
results guided the rule. Fixed before two new Fashion-MNIST
tasks, it predicts helps for both: TM gives $+0.07$
$[-0.17,0.30]$ on sequential Fashion-MNIST (a miss) and
$+0.59$ $[0.32,0.79]$ on its permuted version (a hit),
using five paired seeds and the unchanged recipe.

\section{Conclusion}
\label{sec:conclusion}

A diagonal SSM kernel bank is a Szeg\H{o} rational dictionary.
TM reconditions that dictionary on the same poles, improving
finite-budget learning in the controlled setting and reducing
initialization sensitivity in our deep-model experiments.
The span is unchanged for distinct poles; geometric effective
rank does not measure a selective model's total capacity.

\section{Limitations}
\label{sec:limitations}

TM-SSM targets time-invariant diagonal banks; Mamba measurements
characterize instantaneous pole geometry.
Proposition~\ref{prop:capacity} describes fixed-pole linear-readout
optimization; deep-network evidence is empirical.
TM orthogonality holds in $H^2(\mathbb D)$; finite-window behavior
depends on pole time constants and sequence length.
Capacity-limited tasks benefit from de-collapsing; data-limited
tasks can favor smaller models, selected on validation data.\label{sec:technical-end}

\noindent\begin{minipage}{\columnwidth}
\section*{Acknowledgments}
This work was supported by the Science and Technology Development Fund
of Macau SAR (Grant Nos.\ 0011/2026/AIJ, 0048/2026/RIA1 and 0020/2023/RIB1)
and the University of Macau Multi-Year Research Grant
(\mbox{MYRG-CRG2025-00028-FST-ICI}).

\quad This work was supported by the High-Level Talents Innovation
Team Project of the Guangdong-Macao In-Depth Cooperation Zone in Hengqin
(Grant No.\ 2630004018939) and the National Natural Science Foundation
of China (Grant No.\ 62506084).

\quad This work was supported by the National Natural Science Foundation
of China (Grant No.\ 62606111) and the China Postdoctoral Science
Foundation (Grant No.\ 2026M800688).

\quad Generative AI tools were used for language polishing.

\end{minipage}

\appendix
\section*{Technical Appendices}
\setcounter{equation}{0}
\renewcommand{\theequation}{A.\arabic{equation}}
\newtheorem{applemma}{Lemma}[section]
\theoremstyle{remark}
\newtheorem{appremark}{Remark}[section]
\newcommand{\T}{\mathbb{T}}
\newcommand{\N}{\mathbb{N}}
\noindent This supplement contains the proofs, numerical verifications,
measurement protocols, and extended experimental material of the main
paper. Statement numbers (Theorem~1, Proposition~2, \dots) refer to the
main paper; items numbered (A.$x$) are local. We restate what is needed:
the layer kernel $K[t]=\sum_n c_n\gamma_n\lambda_n^t$ with
$\lambda_n\in\D$, $\gamma_n=\sqrt{1-|\lambda_n|^2}$; the normalized
Szeg\H{o} atom $e_a(z)=\sqrt{1-|a|^2}/(1-\bar az)$; and the
Takenaka--Malmquist (TM) system
\begin{equation}
\label{eq:app-tm}
B_n(z)=\frac{\sqrt{1-|a_n|^2}}{1-\bar a_n z}
\prod_{k=1}^{n-1}\frac{z-a_k}{1-\bar a_k z}.
\end{equation}

\section{Proofs}
\label{app:proofs}

Throughout, $k_a(z)=(1-\bar az)^{-1}$ is the reproducing kernel of
$\Hardy(\D)$, characterized by $\ip{k_a}{f}=f(a)$; $e_a=\sqrt{1-|a|^2}\,
k_a$; and $b_a(z)=(z-a)/(1-\bar az)$ is \emph{inner} ($|b_a|=1$ on the
circle), so multiplication by $b_a$ is an isometry of $\Hardy(\D)$.

\paragraph{Theorem~1 (SSM--Szeg\H{o} equivalence).}
The Taylor coefficients of $e_a$ are
$\hat e_a[k]=\sqrt{1-|a|^2}\,\bar a^{\,k}$. Setting $a=\bar\lambda$ gives
$\hat e_{\bar\lambda}[k]=\sqrt{1-|\lambda|^2}\,\lambda^k=\gamma\lambda^k$,
which is the impulse response of $x_t=\lambda x_{t-1}+u_t$,
$y_t=\gamma x_t$ by induction. The map $f\mapsto(\hat f_k)$ is the
standard isometry $\Hardy(\D)\to\ell^2(\N_0)$ (Parseval on the circle);
linear combinations and real parts follow immediately. \hfill$\square$

\paragraph{Lemma~1 (Gram of Szeg\H{o} atoms).}
By reproduction, $\ip{k_a}{k_b}=k_b(a)=(1-a\bar b)^{-1}$; scaling by the
unit-norm constants gives
$\ip{e_a}{e_b}=\sqrt{(1-|a|^2)(1-|b|^2)}/(1-a\bar b)$. (Equivalently,
sum the geometric series $\sum_k a^k\bar b^k=(1-a\bar b)^{-1}$.)
\hfill$\square$

\paragraph{Proposition~1 (Large-$N$ law).}
Let $a_1,\dots,a_N$ be i.i.d.\ from a law $\pi$ supported on
$\{|a|\le r_{\max}<1\}$ and $g(a,b)=|\ip{e_a}{e_b}|^2\in[0,1]$ from
Lemma~1. Unit-norm atoms give $\operatorname{tr}G=N$ and
$\|G\|_F^2=N+\sum_{n\ne m}g(a_n,a_m)$. The off-diagonal sum is a
$U$-statistic of degree two; by the strong law for $U$-statistics,
$\tfrac{1}{N(N-1)}\sum_{n\ne m}g(a_n,a_m)\to c:=\E_{a,b\sim\pi}\,g(a,b)$
almost surely. Hence $\|G\|_F^2=N+N(N-1)c+o(N^2)$ and
$\PR(G)=N^2/\|G\|_F^2\to1/c$ a.s. Finally, on the compact pole disk,
$g(a,b)\ge((1-r_{\max}^2)/(1+r_{\max}^2))^2>0$, so $c>0$. \hfill$\square$

\begin{figure}[t]
\centering
\includegraphics{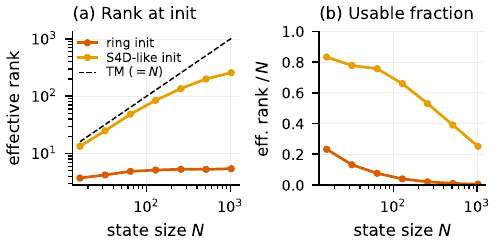}
\caption{Collapse worsens with state dimension (analytic Gram at
initialization, $8$ seeds; the qualitative content of main paper
Proposition~1, plotted for $\effrank$; both counts are tabulated in
this section). (a)~Ring-init
effective rank saturates near $5$ while TM grows as $N$ (dashed);
(b)~the effective-rank fraction falls toward zero; even S4D-Lin placement
degrades from $0.83$ to $0.25$.}
\label{fig:app-scaling}
\end{figure}

\begin{appremark}[Beyond i.i.d.]
\label{rem:empirical}
The i.i.d.\ assumption can be replaced by: the empirical pole measure
$\mu_N=\tfrac1N\sum_n\delta_{a_n}$ converges weakly to some $\mu$
supported in $\{|a|\le r_{\max}\}$. Then
$\tfrac1{N^2}\sum_{n,m}g(a_n,a_m)\to\iint g\,d\mu\,d\mu=:c_\mu$ because
$g$ is bounded and continuous on the compact support, and
$\PR\to1/c_\mu$ by the same computation. The extension requires convergence of the empirical measure; the
finite-$N$ S4D-Lin curve is reported as a measurement. A pole law
whose radius cap approaches one with $N$ can escape the fixed-support
assumption. TM changes the atoms themselves, so this raw-dictionary
limit does not apply to its orthonormal system.
\end{appremark}

\paragraph{The two diversity counts agree qualitatively.}
Proposition~1 is stated for the participation ratio $\PR$ because
$\|G\|_F^2$ is a $U$-statistic in the poles and admits a strong law
directly; the spectral entropy $\effrank$ used throughout the
measurements is not a smooth functional of the entries. The two are
not equal --- $\PR\le\effrank$ in general, since the entropy is the
more forgiving of the two --- but they carry the same verdict on the
same draws (analytic Gram at initialization, $8$ seeds):

\begin{center}
\small
\begin{tabular}{rrrrr}
\toprule
& \multicolumn{2}{c}{ring init} & \multicolumn{2}{c}{S4D-Lin} \\
\cmidrule(lr){2-3}\cmidrule(lr){4-5}
$N$ & $\effrank$ & $\PR$ & $\effrank$ & $\PR$ \\
\midrule
$16$   & $3.7$ & $2.6$ & $13.3$  & $11.8$ \\
$64$   & $4.9$ & $2.9$ & $48.5$  & $40.6$ \\
$256$  & $5.3$ & $3.1$ & $135.7$ & $96.6$ \\
$1024$ & $5.4$ & $3.1$ & $257.9$ & $141.5$ \\
\bottomrule
\end{tabular}
\end{center}

\noindent
Under ring initialization both saturate --- at ${\approx}5$ and
${\approx}3$ --- while $N$ grows by $64\times$. Under S4D-Lin
placement both grow but sublinearly, so the effective-rank \emph{fraction}
falls either way ($0.25$ and $0.14$ at $N{=}1024$). Every conclusion
in the main paper is invariant to which of the two is used; we report
$\effrank$ because it is the standard choice
\citep{roy2007effective} and the more conservative one for our thesis,
in that it credits the raw bank with a larger effective-rank summary than $\PR$
does.

\paragraph{Theorem~2 (TM orthonormality).}
Write $B^{(n)}=\prod_{k\le n}b_{a_k}$ ($B^{(0)}\equiv1$), so
$B_n=e_{a_n}B^{(n-1)}$. Each $b_{a_k}$ is inner, hence
$\|B_n\|=\|e_{a_n}\|=1$. For orthogonality, recall the model space
$K_{B^{(n)}}=\Hardy(\D)\ominus B^{(n)}\Hardy(\D)$, of dimension $n$ and
spanned by $\{e_{a_1},\dots,e_{a_n}\}$ (reproducing kernels for distinct
poles; confluent derivatives for repeated ones)
\citep{van2000modelling}. \emph{(i)}~$B_n\in K_{B^{(n)}}$: for any
$g\in\Hardy(\D)$,
$\ip{B_n}{B^{(n)}g}=\ip{e_{a_n}}{b_{a_n}g}
=\sqrt{1-|a_n|^2}\,b_{a_n}(a_n)g(a_n)=0$ since
$b_{a_n}(a_n)=0$. \emph{(ii)}~$B_n\perp K_{B^{(n-1)}}$: every
$h\in K_{B^{(n-1)}}$ is orthogonal to $B^{(n-1)}\Hardy(\D)\ni B_n$.
Induction gives $\ip{B_i}{B_j}=\delta_{ij}$; the nested spans follow by
dimension count, and uniqueness of Gram--Schmidt gives the last claim.
\hfill$\square$

\paragraph{Corollary~1 (Complex infinite-horizon bank).}
$G_{\mathrm{TM}}=I_N$; all eigenvalues equal $1$, so $\kappa=1$ and both
rank measures equal $N$. This does not imply an identity Hessian for real outputs. \hfill$\square$

\paragraph{Proposition~2 (Optimization-accessible capacity).}
For a fixed design and quadratic loss, write $H$ for the Hessian,
$\theta^\star$ for a minimizer and $e_t=\theta_t-\theta^\star$.
Then $e_{t+1}=(I-\eta H)e_t$. In its eigenbasis, the exact
contraction is $|1-\eta\lambda_i|^T$. With
$0<\eta<2/\lambda_{\max}(H)$ and $0<\delta<1$, define
\[
k_{\mathrm{acc}}(\eta,T;\delta)
=\#\{i:|1-\eta\lambda_i|^T\le\delta\}.
\]
For real outputs $2\operatorname{Re}(\Phi c)$, use
$D=2[\operatorname{Re}\Phi,-\operatorname{Im}\Phi]$ and
$H=D^\top D$ for $\tfrac12\|D\theta-y\|^2$, including any sample
normalization. The implemented output $\operatorname{Re}(\Phi c)$
with MSE instead has $H=2D_0^\top D_0/n$, where
$D_0=[\operatorname{Re}\Phi,-\operatorname{Im}\Phi]$.
Thus output and loss scaling must be carried into the Hessian.
The controlled residual predictions already use the real design
and target projections. The old first-order threshold count is not
this definition; the derived count of $19$ is withdrawn.
\hfill$\square$

\paragraph{Correlated inputs.}
For complex outputs, fixed poles, a quadratic loss and stationary
input with spectral density $m\le S(\omega)\le M$, $m>0$, the
population Hessian satisfies $mG\preceq H\preceq MG$ up to the
common loss normalization. Hence
$\kappa(H)\le(M/m)\kappa(G)$ and
$\kappa(H)\ge(m/M)\kappa(G)$. Infinite-horizon TM gives
$\kappa(H)\le M/m$; truncated TM uses its finite-window Gram.
Real outputs require the real design above; the argument does not
cover learned nonlinear features.

\begin{appremark}
Proposition~2 is stated for plain gradient descent to isolate the
geometry; Adam's diagonal preconditioner rescales \emph{coordinates},
not eigendirections, and cannot whiten a non-diagonal $G$ --- consistent
with the optimizer study (Section~\ref{app:opt}), where only a
non-diagonal preconditioner (Muon) recovers part of the gap and none
recovers the rank.
\end{appremark}


\paragraph{Stable streaming realization (main text).}
For distinct poles the atoms and TM functions span the same nested
chain of model spaces (Theorem~2), so the change of basis $R$ with
$[\,e_{a_1},\dots,e_{a_N}]=[\,B_1,\dots,B_N]R$ is invertible and
upper-triangular; its entries have the closed form
$R_{ij}=\ip{B_i}{e_{a_j}}=\overline{\sqrt{1-|a_j|^2}\,B_i(a_j)}$ (by
reproduction), computable stably from the poles alone. Writing kernels as
row-vector products, $K=\mathrm{Re}\,C[B_1,\dots,B_N]^\top
=\mathrm{Re}\,CR^{-\top}[e_{a_1},\dots,e_{a_N}]^\top$, which is a
diagonal SSM with eigenvalues $\bar a_n$ and readout
$\tilde C=CR^{-\top}$. \hfill$\square$

\paragraph{Proposition~A1 (Stationary ensembles hide pole angles).}
\emph{If $\hat f_k=\sqrt{S_k}\,\varepsilon_k e^{i\varphi_k}$ with
independent uniform phases and $\E\varepsilon_k^2=1$, then
$\E|\ip{f}{e_a}|^2=(1-|a|^2)\sum_k S_k|a|^{2k}$, independent of
$\arg a$; the expected-energy-optimal shared subspace is spanned by the
top Fourier modes.} (Stated in prose in the main text's
``Scope of pole placement'' paragraph.)
With $\hat f_k=\sqrt{S_k}\varepsilon_ke^{i\varphi_k}$ and
$\hat e_a[k]=\sqrt{1-|a|^2}\,\bar a^k$, independence and uniform phases
kill all cross terms:
$\E|\ip{f}{e_a}|^2=(1-|a|^2)\sum_kS_k|a|^{2k}$, free of $\arg a$. The
process is wide-sense stationary with spectral weights $S_k$; its
covariance is diagonal in the Fourier basis, so the expected-energy
optimal $n$-dimensional shared subspace is the top-$n$ Fourier modes
(Karhunen--Lo\`eve). \hfill$\square$

\begin{applemma}[Grid truncation]
\label{lem:app-alias}
Let $\rho=\max_n|a_n|<1$ and choose $1<R<1/\rho$ (any $R>1$
if $\rho=0$). Write $C_n(R)=\max_{|z|=R}|B_n(z)|$. If
$\tilde b_n[k]$ is obtained from an $M$-point circle grid, then
\[
|\tilde b_n[k]-b_n[k]|
\le\frac{C_n(R)R^{-(k+M)}}{1-R^{-M}},\qquad k<M.
\]
For the exact length-$L$ coefficient bank $B_L$, its Gram obeys
$I-B_LB_L^*=\sum_{k\ge L}b[k]b[k]^*\succeq0$.
\end{applemma}
\begin{proof}
The rational function $B_n$ is analytic on $|z|\le R$, including
repeated-pole cases. Cauchy's estimate gives
$|b_n[k]|\le C_n(R)R^{-k}$. The DFT aliases coefficients as
$\tilde b_n[k]=\sum_{j\ge0}b_n[k+jM]$; summing the geometric
bound proves the first claim. Splitting the infinite orthonormal
coefficient Gram into retained columns and tails proves the second.
\end{proof}

\begin{appremark}[Finite windows]
\label{rem:alias}
The constants depend on the pole sequence and on $R$; a bound with
only a fixed multiple of $\rho^k$ is not uniform at repeated poles.
Increasing the FFT grid controls aliasing but does not remove the
exact truncation tail. Neither infinite-horizon orthogonality nor
small normalized coherence alone establishes an identity real-output
Hessian. We report finite-window measurements below.
\end{appremark}

\paragraph{Measured on the trained checkpoints.}
The bound above is worst-case in $\rho$; what matters in practice is
where training actually puts the poles relative to the window. We
therefore recompute the finite-window Gram of the TM bank for
\emph{every} trained TM checkpoint (all layers, all seeds) at each
task's own convolution length $L$, on the same $M{=}4L$ grid the model
uses, in complex128. Write
$\tau=-1/\log\max_n|a_n|$ for the longest pole time constant in tokens,
and let the \emph{coherence} be the largest off-diagonal entry of the
Gram after unit-normalizing each truncated kernel --- the quantity that
measures loss of orthogonality proper, as opposed to loss of norm.

\begin{table}[t]
\centering
{\small
\setlength{\tabcolsep}{2.2pt}
\begin{tabular}{llrrrcc}
\toprule
Task & init & $L$ & $\tau$ & $\tau/L$
& \multicolumn{2}{c}{coherence} \\
\cmidrule(lr){6-7}
 & & & & & med & max \\
\midrule
sMNIST  & ring    & $784$   & $101$ & $0.128$ & $7{\times}10^{-9}$  & $1{\times}10^{-7}$ \\
sMNIST  & S4D-Lin & $784$   & $947$ & $1.208$ & $0.72$              & $0.97$ \\
psMNIST & ring    & $784$   & $96$  & $0.123$ & $5{\times}10^{-9}$  & $3{\times}10^{-7}$ \\
psMNIST & S4D-Lin & $784$   & $935$ & $1.193$ & $0.59$              & $0.85$ \\
sCIFAR  & ring    & $1024$  & $183$ & $0.178$ & $9{\times}10^{-12}$ & $8{\times}10^{-6}$ \\
sCIFAR  & S4D-Lin & $1024$  & $993$ & $0.970$ & $0.82$              & $0.95$ \\
SC35    & ring    & $16000$ & $294$ & $0.018$ & $2{\times}10^{-15}$ & $9{\times}10^{-15}$ \\
SC35    & S4D-Lin & $16000$ & $958$ & $0.060$ & $1{\times}10^{-14}$ & $3{\times}10^{-14}$ \\
IMDB    & ring    & $4096$  & $103$ & $0.025$ & $5{\times}10^{-16}$ & $1{\times}10^{-15}$ \\
IMDB    & S4D-Lin & $4096$  & $945$ & $0.231$ & $1.2{\times}10^{-3}$ & $9.9{\times}10^{-3}$ \\
\bottomrule
\end{tabular}}
\caption{Finite-window TM orthogonality after pole training, measured
on every TM checkpoint (all layers, all $5$ seeds) at the task's own
$L$ with $M{=}4L$, in complex128. $\tau$ is the longest trained pole
time constant; coherence is the largest off-diagonal of the
unit-normalized truncated Gram. In these measurements, coherence tracks $\tau/L$; this is
an empirical trend, not a general radius-independent law.}
\label{tab:app-window}
\end{table}

Table~\ref{tab:app-window} shows the following empirical trend: coherence
tracks $\tau/L$ across fifteen orders of magnitude, and the only
inversions are between pairs whose $\tau/L$ differ by under $5\%$,
where the ordering is not resolved. Whenever
$\tau/L\lesssim0.2$ the truncated bank is orthonormal to machine
precision: coherence at most $8{\times}10^{-6}$, and the finite-window
effective rank is $64.00$ to two decimals. Orthogonality degrades only
when the longest time constant approaches the window itself; at
$\tau/L\approx1$ the coherence rises to ${\approx}0.9$. The deviation
is a property of the window, not of the construction.

The practical consequence is favorable. Trained ring poles stay at
$\tau=96$--$294$ on these tasks, well inside every window, so the TM
bank used for the headline paired comparisons --- which are all
reported at ring poles --- is nearly orthogonal at the measured finite-window precision;
exact orthonormality holds in $\Hardy(\D)$. S4D-Lin instead drives poles to the radius
cap ($\tau\approx950$), so it truncates whenever $L\lesssim10^3$; that
is a statement about pairing a long-memory placement with a short
window, and it is repaired by either a longer window or a placement
with smaller $\tau$. The two long-window tasks make the point directly:
at $L{=}16000$ (SC35) and $L{=}4096$ (IMDB) even the radius-capped
S4D-Lin poles sit at $\tau/L\le0.23$, and their truncated banks retain
a coherence of at most $3{\times}10^{-14}$ and $10^{-2}$ respectively
--- the latter sitting just past the empirical threshold.

\paragraph{Relation to the effective ranks in main-paper Table~2.}
The two measurements use different windows and are not directly
comparable. Main-paper Table~2 reports the training-time diagnostic,
which evaluates the bank on a probe window capped at $1024$ samples,
$\min(L,1024)$; this table uses each task's full convolution length.
The two coincide wherever $L\le1024$ --- sMNIST, psMNIST and sCIFAR ---
and separate on SC35 and IMDB, whose true windows are $16\times$ and
$4\times$ longer. Recomputing these checkpoints on the capped probe
window reproduces those entries for S4D-Lin ($62.5$ on SC35 and
$62.2$ on IMDB, against $62.8$ and $62.5$ reported), which is the same
agreement the other three tasks already show. The apparent discrepancy
is therefore the $\tau/L$ law read at two window lengths, not two
values of one quantity: the rank deficit that a $1024$-sample probe
attributes to S4D-Lin has disappeared by the length at which those
models actually operate.

\begin{appremark}[Why HiPPO's orthogonality does not survive
diagonalization]
\label{rem:hippo}
HiPPO \citep{gu2020hippo} constructs a dense, highly non-normal state
matrix so that the state carries the projections of the input history
onto \emph{orthogonal polynomials}; the orthogonality lives in that
mixed realization. Diagonal models keep only the eigenvalues, and the
change of basis is catastrophically non-unitary --- the eigenvector
matrix of the HiPPO matrix has entries growing exponentially in the
state size, which is precisely why S4D abandons direct diagonalization
\citep{gu2022parameterization}. In diagonal coordinates each mode's impulse response
is a bare damped exponential, i.e.\ a Szeg\H{o} atom, and orthogonality
is not invariant under a non-unitary change of coordinates: the
polynomial family is a well-conditioned linear combination of
exponential atoms in exactly the way orthogonal polynomials are of
monomials, and the exponentially large eigenvector conditioning is the
\emph{same fact} as the near-collinearity of the atoms
(Lemma~1 of the main text). The special readout that would undo the
collinearity --- the eigenvector rows --- is a measure-zero
configuration that random initialization does not know and, by
Proposition~2, first-order optimization does not find. The TM
construction is the same orthonormalization step performed natively in
the coordinates the field actually uses: Legendre is to monomials what
TM is to Szeg\H{o} atoms.
\end{appremark}

\begin{appremark}[Relation to Takenaka--Malmquist systems used
elsewhere in deep learning]
\label{rem:amo}
Takenaka--Malmquist systems have appeared in learned models before, so
it is worth stating precisely what is and is not new here. Adaptive
Mamba Neural Operators \citep{song2026adaptive} construct TM systems as
reproducing kernels for a Mamba-style neural operator, in order to
represent solution manifolds of partial differential equations on
irregular geometries and meshes; the TM system is the representation
the architecture is built around. Cheng et al.\
\citep{cheng2024deep} likewise use stochastic AFD as a \emph{fixed}
feature extractor. In both cases a rational system is chosen to define
a new model.

Our object is different in three ways. First, we do not introduce a
rational architecture: we take the kernel bank a diagonal SSM
\emph{already has} --- its own trained poles --- and show that this
bank is a Szeg\H{o} dictionary whose Gram matrix is measurably
collapsed, which is a statement about existing models
(S4D, S5, LRU, Mamba) rather than about a new one. Second, the repair
is constrained to be span-preserving on those same ordered poles and
multiplicities, so raw and TM differ only in coordinates; that
constraint is what makes the matched comparisons of the main paper
causal, and it is not required if one is free to design the basis.
Third, the analysis is an optimization statement --- accessible
capacity under a finite budget --- rather than an approximation-theoretic
one. To our knowledge neither the collapse diagnosis nor the
same-pole closed-form repair has been reported.
\end{appremark}

\section{Numerical Verification}
\label{app:verify}

\begin{figure}[t]
\centering
\includegraphics{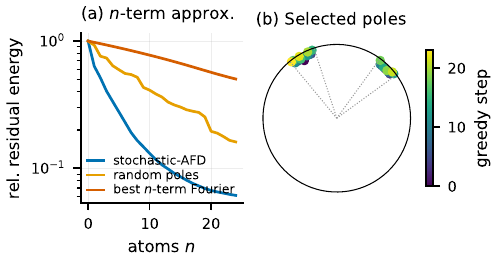}
\caption{Greedy stochastic-AFD selection on a damped-resonance ensemble.
(a)~$n$-term residual energy: adaptive rational atoms dominate random
poles and the best $n$-term Fourier approximation in the resonant regime
(cf.\ Proposition~A1 for the stationary regime, where Fourier is optimal).
(b)~Selected poles recover the two true frequency bands (dotted rays)
and the decay radii.}
\label{fig:app-theory}
\end{figure}

The following checks document the construction; the reference implementation
includes the core basis checks. Float32 unless noted.
\begin{enumerate}\itemsep2pt
\item \emph{Equivalence.} The impulse response of the
$\gamma$-normalized recurrence and the Szeg\H{o} coefficient sequence
agree to $2.4{\times}10^{-8}$ (max abs., $L{=}256$).
\item \emph{TM orthonormality.} On an $M{=}4096$ grid with $N{=}32$ ring
poles, $\|G-I\|_\infty=4.1{\times}10^{-7}$; truncated time-domain
kernels at $L{=}2048$ deviate by $4.8{\times}10^{-7}$.
\item \emph{Closed form vs.\ QR.} In float64 each TM kernel aligns with
its QR counterpart to $8.5{\times}10^{-12}$ in the per-atom metric
$\max_n|1-|\ip{B_n}{q_n}||$. We report alignment rather than vector
difference deliberately: at $\kappa(G)\approx2{\times}10^{13}$ the
near-null-space QR directions are not individually determined --- the
max-abs difference between corresponding vectors is $O(1)$ in
\emph{either} precision, and the QR basis map loses its Lipschitz
constant in the poles ($\sup\|\Delta\mathrm{basis}\|/\|\Delta a\|$
reaches $1.3{\times}10^{5}$ on clustered poles vs.\ ${\le}35$ for the
closed form). The closed form's pole gradients match the fp64 reference
to $10^{-6}$ in fp32 and $10^{-15}$ in fp64, \emph{independent of}
$\kappa$ over the measured range $10^{13}$--$10^{14}$. In float32, QR
alignment itself breaks down ($5.3{\times}10^{-2}$). A structural
observation from the same sweep: random ring dictionaries are severely
coherent at \emph{every} radius --- at $r_{\max}=0.6$ the atoms approach
delta kernels and $\effrank$ drops to $1.7$ --- so no random draw
escapes ill-conditioning; conditioning must be constructed, not sampled.
\item \emph{Gram preconditioning $\equiv$ TM (idealized).} In a
single-layer least-squares setting, plain gradient descent
right-preconditioned by $G^{-1}$ produces outputs identical to plain
gradient descent in the TM basis: max output difference
$1.3{\times}10^{-12}$ over $200$ steps (float64). This is the algebraic
identity behind the substitute study (main paper Section~4.3); its
\emph{runtime} failure is numerical, not conceptual
(Section~\ref{app:opt}).
\item \emph{Greedy selection on resonant ensembles.} For $512$ signals,
each a sum of three damped sinusoids (decay radii $0.96$--$0.99$, two
frequency bands) plus noise, $16$ greedy atoms leave $8.1\%$ residual
energy vs.\ $28.9\%$ (random poles) and $64.7\%$ (best $16$ Fourier
bins); selected poles recover the true bands and radii
(Figure~\ref{fig:app-theory}).
\end{enumerate}

\section{Repeated and Near-Repeated Poles}
\label{app:repeated}

The multiplicity clause of Theorem~2 is the one part of the
construction whose practical value the main paper asserts rather than
measures: every trained run reported there keeps its poles distinct.
This section supplies the controlled comparison promised in main-paper
Section~4.3.

\paragraph{Protocol.}
We take $N/2=32$ distinct ring poles (fixed seed) and duplicate each
one at a radial offset, sweeping the offset until the two copies
coincide exactly. All quantities are computed in float64 at $L{=}784$
(the psMNIST length), and we index the sweep by the resulting minimum
pairwise pole separation $\Delta$ rather than by the raw offset. Two
gradient norms are reported. The \emph{control} objective $\|K\|^2$ has
an analytically \emph{zero} gradient for any construction whose columns
are orthonormal, so a nonzero value is pure numerical noise. The
\emph{fit} objective is a least-squares projection of a fixed target
onto the bank; its true gradient does not vanish, so it probes
usability rather than conditioning alone.

\begin{table}[t]
\centering
{\scriptsize
\setlength{\tabcolsep}{2.6pt}
\begin{tabular}{lccccc}
\toprule
$\Delta$ & $\effrank$ & $\kappa$ & coherence & $\|g\|_{\text{ctrl}}$ & $\|g\|_{\text{fit}}$ \\
\midrule
\multicolumn{6}{l}{\emph{raw Szeg\H{o}}}\\
$3.0{\times}10^{-3}$ & $4.04$ & $3.6{\times}10^{31}$ & $0.99991$ & $3.7{\times}10^{-11}$ & $441$ \\
$2.8{\times}10^{-5}$ & $4.17$ & $3.5{\times}10^{31}$ & ${\approx}1$ & $3.9{\times}10^{-11}$ & $479$ \\
$2.8{\times}10^{-10}$ & $4.17$ & $3.5{\times}10^{31}$ & ${\approx}1$ & $3.9{\times}10^{-11}$ & $479$ \\
$0$ (exact) & $4.17$ & $3.5{\times}10^{31}$ & ${\approx}1$ & $3.9{\times}10^{-11}$ & $479$ \\
\midrule
\multicolumn{6}{l}{\emph{QR}}\\
$3.0{\times}10^{-3}$ & $64.00$ & $1.000$ & $4.9{\times}10^{-16}$ & $3.8$ & $3.6{\times}10^{3}$ \\
$2.8{\times}10^{-5}$ & $64.00$ & $1.000$ & $7.5{\times}10^{-16}$ & $2.5{\times}10^{3}$ & $4.5{\times}10^{5}$ \\
$2.8{\times}10^{-10}$ & $64.00$ & $1.000$ & $7.7{\times}10^{-16}$ & $1.1{\times}10^{7}$ & $2.8{\times}10^{10}$ \\
$0$ (exact) & $64.00$ & $1.000$ & $9.2{\times}10^{-16}$ & $3.4{\times}10^{7}$ & $1.4{\times}10^{8}$ \\
\midrule
\multicolumn{6}{l}{\emph{TM (ours)}}\\
$3.0{\times}10^{-3}$ & $64.00$ & $1.000$ & $9.0{\times}10^{-16}$ & $3.7{\times}10^{-11}$ & $483$ \\
$2.8{\times}10^{-5}$ & $64.00$ & $1.000$ & $1.1{\times}10^{-15}$ & $3.9{\times}10^{-11}$ & $437$ \\
$2.8{\times}10^{-10}$ & $64.00$ & $1.000$ & $1.1{\times}10^{-15}$ & $3.9{\times}10^{-11}$ & $440$ \\
$0$ (exact) & $64.00$ & $1.000$ & $1.1{\times}10^{-15}$ & $3.9{\times}10^{-11}$ & $440$ \\
\bottomrule
\end{tabular}
}
\caption{Duplicated poles, $N{=}64$ ($32$ distinct poles each doubled),
$L{=}784$, float64. $\Delta$ is the minimum pairwise pole separation;
$\kappa$ and coherence are those of the normalized Gram. Gradients are
taken through the pole parameterization. Four of the seven swept
separations are shown; the three omitted rows give the same qualitative
comparison. Neither gradient column is monotone
in $\Delta$ --- see the text.}
\label{tab:app-repeated}
\end{table}

\paragraph{A three-way separation.}
Table~\ref{tab:app-repeated} separates the three constructions by
\emph{different} failure modes, which is why neither diagnostic alone
suffices.

The raw bank fails on conditioning: $\kappa\approx3.5{\times}10^{31}$
and a coherence indistinguishable from $1$ at every separation,
confirming the rank deficiency asserted in main-paper Section~4.3. Its
effective rank is worth reading carefully. It sits near $4.2$
throughout, but this is \emph{not} caused by the duplication --- a raw
ring bank of this size is already collapsed to ${\approx}5$ before any
pole is doubled (main paper Figure~1). Duplication registers in the
condition number and the coherence, which saturate at exactly $1$,
rather than in $\effrank$, which has almost no further room to fall.

QR fails on differentiability, not on orthogonality. It restores the
Gram perfectly at \emph{every} separation, exact coincidence included:
$\effrank=64.00$, $\kappa=1.000$, coherence ${\le}10^{-15}$. But its
control gradient --- analytically exactly zero --- reaches
$3.4{\times}10^{7}$, and its fit gradient inflates by about seven
orders of magnitude. The inflation is not monotone in $\Delta$: the
worst case is just \emph{before} coincidence
($\Delta{=}2.8{\times}10^{-10}$), not at it, since exactly equal
columns are annihilated cleanly whereas columns differing at the edge
of working precision are not. The practically relevant regime is the
near-repeated one, and that is where QR is worst.

TM passes both. Its Gram matches QR's to within round-off, its control
gradient stays at $3.9{\times}10^{-11}$ --- the analytic zero, to
float64 accuracy --- and its fit gradient stays in $[421,483]$ across
the entire sweep, exact coincidence included. No quantity in the TM
block varies materially as the poles merge, which is the numerical
content of the confluent continuation.

\paragraph{Scope.}
This sweep is strictly more adversarial than anything the reported
experiments encounter: the smallest separation observed after training
is $0.013$ (raw) and $0.022$ (TM), more than four times the loosest
setting swept here. The section therefore establishes that the
construction stays well posed in a regime the benchmarks do not enter;
it does not claim that the reported gains depend on multiplicity
handling. The value of the guarantee is prospective rather than
retrospective: the pole parameterization imposes no minimum-separation
constraint, barrier, or projection (Section~\ref{app:algo}), so
nothing prevents gradient descent from driving two poles together.
Well-posedness at coincidence is what makes it safe to leave the poles
entirely free --- the benchmarks not entering this regime is an
empirical observation about these tasks, not a precondition of the
method.

\section{Reference Implementation}
\label{app:algo}

TM kernel banks use the twelve-step construction below. Inputs are the trainable pole parameters
$\nu,\theta\in\mathbb R^N$, the kernel length $L$, an oversampling
factor $s$ (we use $s{=}4$), and the radius cap
$r_{\max}{=}0.999$. The output is the TM kernel bank
$b_1,\dots,b_N\in\mathbb C^L$.

\smallskip
\hrule\vspace{2pt}
{\small
\begin{enumerate}\itemsep1pt\parskip0pt\leftskip-4pt
\item $r_n \leftarrow r_{\max}\exp(-\exp\nu_n)$
      \hfill\emph{(radius; $0<r_n<r_{\max}<1$ for every $\nu_n\in\mathbb R$)}
\item $a_n \leftarrow r_n e^{i\theta_n}$
\item $M \leftarrow \max(sL,64)$;\quad
      $z_j \leftarrow e^{2\pi ij/M}$, $j=0,\dots,M-1$
\item $d_{nj} \leftarrow 1-\bar a_n z_j$
      \hfill\emph{(never $0$: $|a_n|<1=|z_j|$)}
\item $\gamma_n \leftarrow \sqrt{1-|a_n|^2+\varepsilon}$,\quad
      $\varepsilon=10^{-12}$
\item $e_{nj} \leftarrow \gamma_n/d_{nj}$
      \hfill\emph{(Szeg\H{o} atom on the grid)}
\item $\varphi_{nj} \leftarrow (z_j-a_n)/d_{nj}$
      \hfill\emph{(Blaschke factor; $|\varphi_{nj}|=1$)}
\item $P_{0j}\leftarrow 1$;\quad
      $P_{nj}\leftarrow \prod_{k\le n}\varphi_{kj}$
      \hfill\emph{(cumulative product over $n$)}
\item $B_{nj} \leftarrow e_{nj}P_{n-1,j}$
\item $b_n \leftarrow \mathrm{FFT}_j(B_{n\cdot})/M$, first $L$ taps
\item $K_h \leftarrow \operatorname{Re}\sum_n c_{hn}b_n$
      \hfill\emph{(real kernel; $c\in\mathbb C^{H\times N}$ learned)}
\item \textbf{return} $b$, $K$
\end{enumerate}}
\vspace{2pt}\hrule
\smallskip

\paragraph{Repeated and near-duplicate poles.}
No special case is needed. Step~4 stays bounded away from zero for any
poles in $\D$, so the recursion is defined even at exact coincidence;
the extra Blaschke factor then supplies the confluent derivative
direction of Theorem~2 automatically. This is precisely where the QR
route fails: its truncated atom matrix becomes rank deficient and the
orthogonalization is no longer differentiable in the poles.

\paragraph{Ordering.}
Step~8 fixes an order. Different orders give different nested prefixes
$\spn\{B_1,\dots,B_m\}$, but for distinct poles the \emph{full} span at
$m{=}N$ is the same raw Szeg\H{o} span for every ordering, so the
layer's function class is order independent; only the coordinates
change. We keep the initialization order fixed throughout training and
never re-sort.

\paragraph{Ordering does not matter downstream either.}
The previous paragraph is an argument about spans; whether the change of
coordinates matters to optimization is an empirical question, so we
measured it. Holding the pole \emph{multiset} fixed, we retrained under
eight orderings --- the identity used everywhere else in the paper plus
seven random permutations with fixed seeds --- at three seeds each and
for \emph{both} bases, in three configurations: $144$ runs
(Table~\ref{tab:app-order}).

The raw Szeg\H{o} bank is the control. Its dictionary is a set, so
permuting the poles cannot change it, and its spread across orderings is
therefore the pipeline's own numerical floor, measured under exactly the
same protocol rather than imported from another table. The multiset is
verified rather than assumed: we hash the sorted pole list at
initialization, and within every seed of every configuration all eight
orderings produce a single hash for both bases, so only the order
differs.

\begin{table}[t]
\centering
{\small
\setlength{\tabcolsep}{3.4pt}
\begin{tabular}{llcccc}
\toprule
& & \multicolumn{2}{c}{across-ordering s.d.} & \multicolumn{2}{c}{ratio} \\
\cmidrule(lr){3-4}\cmidrule(lr){5-6}
Task & poles & TM & raw (floor) & est. & $95\%$ CI \\
\midrule
psMNIST & ring      & $0.119$ & $0.103$ & $1.16$ & $[0.81,1.73]$ \\
psMNIST & real axis & $0.144$ & $0.187$ & $0.77$ & $[0.56,1.07]$ \\
sMNIST  & ring      & $0.046$ & $0.066$ & $0.69$ & $[0.47,1.05]$ \\
\bottomrule
\end{tabular}
}
\caption{Ordering ablation, $144$ runs. Standard deviation of test
accuracy (points) across eight orderings of one fixed pole multiset, at
fixed seed, averaged over three seeds. The raw bank's dictionary is
order-invariant by construction, so its column is the pipeline noise
floor for that configuration. The interval is a $4{\times}10^3$-resample
bootstrap over the eight orderings; it contains $1$ in every
configuration, consistent with no ordering effect.}
\label{tab:app-order}
\end{table}

Ordering has no measurable effect on TM in any configuration. The ratio
of TM's across-ordering spread to the order-invariant floor is $1.16$,
$0.77$ and $0.69$, and its bootstrap interval contains $1$ every time.
We read this as a null result and claim nothing sharper: with three
seeds and eight orderings these spreads are themselves imprecise, so
the evidence supports ``indistinguishable from a bank on which ordering
provably does nothing'' and does not support any ranking between the
two bases. The ablation also reproduces the headline effects, confirming that
these reruns instantiate the reported experiment: the pooled gaps
are $+0.87$ points on psMNIST ring and $+0.15$ on sMNIST, both inside
the paired intervals main-paper Table~2 reports ($+0.98$, CI
$[+0.66,+1.34]$; $+0.10$, CI $[+0.03,+0.17]$).

The control is what makes the middle row interpretable, and the reason
is worth stating. Taken alone, TM's $0.144$ on clustered real-axis poles ---
the regime where the nested prefixes differ most, and where order might
plausibly start to matter --- reads like growing order sensitivity
against the $0.119$ on ring poles. But the floor of that configuration
rises further, to $0.187$: the increase belongs to the configuration,
not to TM. Without a control measured in the same configuration the
first reading would have been the natural one, and it would have been
wrong. The accuracy gap on that family is $+3.30$ points ($97.21$
against $93.91$), the largest of the three, consistent with coherence
being what TM repairs.

We therefore treat the ordering as an implementation detail that must be
fixed for reproducibility, not as a hyperparameter to tune. The three
configurations span the two extremes of dictionary geometry ---
well-spread ring poles and maximally coherent real-axis poles --- on two
tasks; the longer-sequence benchmarks were not swept.

\paragraph{Clamping.}
There are exactly two: the radius cap in step~1 and $\varepsilon$ in
step~5. Because the radius is parameterized as
$r=r_{\max}e^{-e^{\nu}}$, stability holds for every real $\nu$ without
projection, clipping, or barrier terms. No Gram matrix is formed,
factored, or inverted anywhere in the path.

\paragraph{Cost and accuracy.}
The construction is $O(NM)$ plus one FFT per layer. Grid aliasing
contributes $O(|a|^{M}/(1-|a|))$; at $s{=}4$ the measured deviation is
$\|G-I\|_\infty=4.1{\times}10^{-7}$
(Section~\ref{app:verify}).

\section{Lossless Streaming Deployment: Details}
\label{app:deploy}

\paragraph{Cascade realization.}
Read \eqref{eq:app-tm} as a signal-flow graph in the delay variable $z$:
with section input $v_0=u$,
\begin{align*}
\tau_n[t] &= \bar a_n\,\tau_n[t-1] + \gamma_n\,v_{n-1}[t],\\
v_n[t] &= \bar a_n\,v_n[t-1] + v_{n-1}[t-1] - a_n\,v_{n-1}[t],
\end{align*}
and $y_h[t]=\mathrm{Re}\sum_nC_{hn}\tau_n[t]$: the first recursion is the
one-pole tap, the second the all-pass section update. The tap chain realizes
exactly $B_n=e_{a_n}\prod_{k<n}b_{a_k}$: $2N$ complex states per channel,
every recursion contractive ($|\bar a_n|<1$; the all-pass is unimodular),
no triangular solve anywhere. Cost is $O(N)$ per step, i.e.\ the diagonal
recurrence with a $2\times$ state constant.

\paragraph{Validation and its scope.}
We evaluate $16$ stored checkpoints: three seeds per initialization on
psMNIST and five per initialization on sCIFAR. Conversion to a diagonal
readout uses the analytic change of basis in float64, followed by an
fp32 cast. Ring-init conversions are ill-conditioned and can lose most
accuracy. Kernel consistency of the fp32 cascade is checked directly on
the first layer over $\min(L,512)$ impulse-response taps, against the
fp64 $M=4L$ training construction. End-to-end accuracy is checked with
a high-oversampling convolution proxy ($M=64L$), not a fully stepwise
implementation of the whole nonlinear model.

\begin{table}[t]
\centering
{\small
\setlength{\tabcolsep}{3pt}
\begin{tabular}{lrrr}
\toprule
Task / init & seeds & kernel difference & proxy $\Delta$ acc. \\
\midrule
psMNIST ring & 3 & $\le3.01{\times}10^{-7}$ & $0.00$ \\
psMNIST S4D & 3 & $0.009$--$0.024$ & $[-0.02,+0.01]$ \\
sCIFAR ring & 5 & $\le3.19{\times}10^{-7}$ & $0.00$ \\
sCIFAR S4D & 5 & $0.022$--$0.030$ & $[-0.03,+0.07]$ \\
\bottomrule
\end{tabular}}
\caption{Deployment checks on all $16$ stored checkpoints. Kernel
difference is the maximum absolute tap difference on the first layer;
proxy accuracy changes are percentage points relative to the trained
$M=4L$ model. S4D finite-grid aliasing/truncation differences are
separated from fp32 recurrence error; they are not all roundoff.}
\label{tab:app-deploy}
\end{table}

The infinite TM cascade is an exact algebraic realization. The
measurements above establish near-identical kernels on the tested
ring checkpoints and small proxy accuracy changes on both pole sets;
they do not establish bitwise equality of finite-grid kernels, or an
end-to-end stepwise-accuracy guarantee for every trained model.

\section{Pretrained-Mamba Measurement Protocol}
\label{app:mamba}

\paragraph{Three proxies.}
All measurements use the released \texttt{state-spaces/mamba-*-hf}
weights (130M/370M/790M/1.4B/2.8B). \emph{Static}: per-channel poles
$\lambda_{h,n}=\exp(\bar\Delta_hA_{h,n})$ at
$\bar\Delta_h=\mathrm{softplus}(\text{dt-bias}_h)$, from the state dict
alone. \emph{Instantaneous}: we run each model on WikiText-103
validation text (GPT-NeoX tokenization; $32$ sequences of $1024$
tokens), capture $\Delta_h(x_t)$ at every layer via a forward hook, and
average the effective rank of the per-token dictionary over $256$
sampled tokens and $64$ channels per layer. \emph{Mixture}: per channel,
$K{=}32$ quantile-spaced values of the empirical $\Delta$ distribution
define a union dictionary of $32\times16$ real-pole atoms whose Gram
(closed-form infinite-horizon Gram in float64) measures a sampled
union of dictionaries. It is not a certified upper bound over all
step sizes or a measure of full selective-model expressiveness. Per-model means:

\begin{center}
\small
\setlength{\tabcolsep}{4pt}
\begin{tabular}{lccccc}
\toprule
 & static & instant.\ & mixture & CV$(\Delta)$ \\
\midrule
130M & $1.75$ & $1.85$ & $2.30$ & $1.57$ \\
370M & $1.71$ & $1.74$ & $2.12$ & $1.07$ \\
790M & $1.70$ & $1.70$ & $2.07$ & $1.04$ \\
1.4B & $1.54$ & $1.49$ & $1.87$ & $1.09$ \\
2.8B & $1.49$ & $1.46$ & $1.80$ & $0.92$ \\
\bottomrule
\end{tabular}
\end{center}

\noindent Static and instantaneous banks have $16$ atoms per channel;
the sampled mixture has $512$ atoms, so its effective rank is reported
as an absolute value rather than divided by $16$. The per-token
$\Delta$ spans $1.6$--$2.1$ decades ($1\%$--$99\%$ quantiles).
Dynamics vary with input while the measured instantaneous dictionaries
remain highly correlated: every $\lambda=\exp(\Delta A)$ with real
negative $A$ lies on $(0,1)$.

\paragraph{Real-axis numerical search.}
The value $4.67/16$ was attained by Adam on logit-parameterized
placements of $16$ real poles in $(0,1)$ ($8$ restarts $\times$
$400$ steps, closed-form Gram objective). Restarts agree to two
decimals. This is a numerical search result, not a global bound.

\paragraph{Mamba-2.}
For \texttt{mamba2-130m} the transition is a per-head scalar, so the
per-head LTI dictionary has $\effrank=1$ identically; we measure its
selectivity on the same text ($16$k tokens, softplus-capture of the
per-head $\Delta$): CV $=1.00$, matching Mamba-1's range --- the
two-routes reading of the main paper.

\begin{figure}[t]
\centering
\includegraphics[width=\columnwidth]{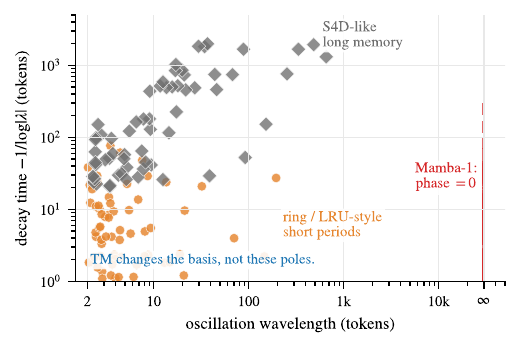}
\caption{LRU-style pole geometry for our setting. For
$\lambda=re^{i\theta}$, $-\!1/\log r$ is the decay time and
$2\pi/|\theta|$ is the oscillation wavelength. Real-axis Mamba-1 has
$\theta=0$ and therefore no finite wavelength diversity. TM changes the
basis induced by a pole set, not the pole geometry itself.}
\label{fig:app-wavelength}
\end{figure}

\begin{figure*}[t]
\centering
\includegraphics{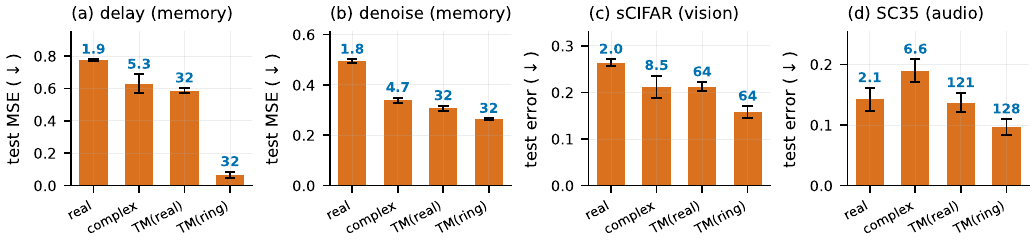}
\caption{Real/complex-pole controls and TM references. The blue
labels give dictionary effective rank. Delay uses five seeds and
denoising three. For classification, real/complex/TM(real) use five
seeds; TM(ring) is a separate two-seed reference ($N=64$ on sCIFAR,
$N=128$ on SC35), not a matched-$N$ fourth rung. The complex control
spreads phases at fixed magnitudes; it is not a measurement of a
trained Mamba-3 model.}
\label{fig:app-ladder}
\end{figure*}

\section{Pole Migration Under Collapse}
\label{app:poles}

Gradient descent does not repair the collapsed dictionary, but it
visibly \emph{fights} it (Figure~\ref{fig:app-poles}): on matched seeds
the raw Szeg\H{o} model drags its poles $5\times$ further from
initialization (mean displacement $0.065$ vs.\ $0.013$) and ends
\emph{more} clustered (min pairwise distance $0.013$ vs.\ $0.022$). The
$16\times$ pole-learning-rate sweep of the main paper (multipliers
$0.25/1/4$) leaves the final rank at $5.3$--$8.3$ (psMNIST) and
$7.1$--$13.2$ (sCIFAR) while accuracy moves
$96.56/96.79/96.20$ and $82.30/82.54/77.81$: more pole motion is not
more diversity. Pole motion is doing repair work that TM obtains in
closed form.

\begin{figure}[t]
\centering
\includegraphics{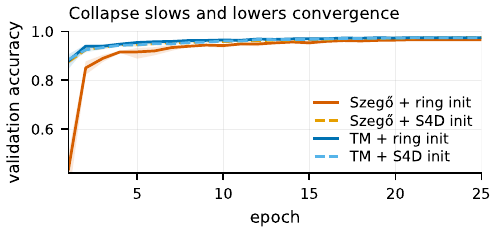}
\caption{Collapse slows and lowers convergence (psMNIST, $N{=}64$,
identical backbone; band = seed min--max). Throughout training the raw
dictionary keeps the rank its init dictates (ring ${\approx}6$,
S4D-Lin ${\approx}49$) while TM holds full rank for every init.}
\label{fig:app-mech}
\end{figure}

\begin{figure}[t]
\centering
\includegraphics{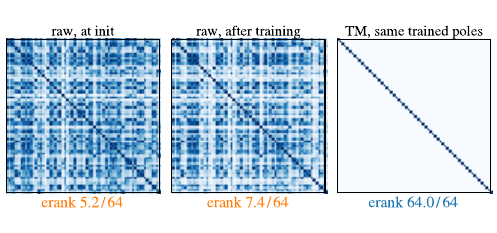}
\caption{``Training never repairs it,'' from a real psMNIST checkpoint
(layer 1, seed 100): the raw Gram is dense at initialization
(erank $5.2$) and still dense after $25$ epochs ($7.4$); the TM basis on
the \emph{same trained poles} is the identity ($64$).}
\label{fig:app-gramtrain}
\end{figure}

\begin{figure}[t]
\centering
\includegraphics{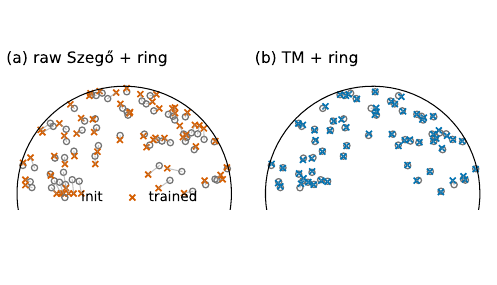}
\caption{Initial (circles) vs.\ trained (crosses) poles, psMNIST
layer~1, matched seed. Without orthogonalization the optimizer moves
poles $5\times$ further and clusters them more tightly.}
\label{fig:app-poles}
\end{figure}

\section{Relation to Effective State-Size}
\label{app:ess}

\begin{figure}[t]
\centering
\includegraphics{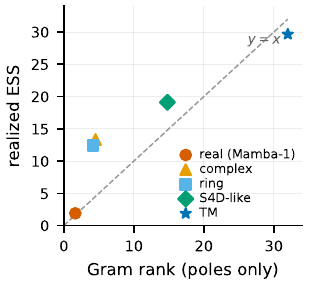}
\caption{Realized effective state-size (random $C$, $N{=}32$) tracks the
$C$-free, data-free dictionary Gram rank across pole configurations. The
collapsed real-pole (Mamba-1) point sits bottom-left; TM sits top-right.}
\label{fig:app-ess}
\end{figure}

\citet{parnichkun2025quantifying} measure memory utilization via the effective
rank of the realized operator's Hankel block (ESS) on trained models.
ESS is a property of the input--output operator --- it depends on the
mixing weights $C$ and, for selective models, on data. Our Gram rank is
upstream: a property of the dictionary alone, no $C$, no forward pass.
It does not bound ESS for arbitrary readouts, which can reweight weak
directions. Computing entropy-ESS on our kernels under random $C$
($N{=}32$), it tracks the dictionary rank across the pole-configuration
ladder (Figure~\ref{fig:app-ess}); the real-pole (Mamba-1) point
realizes ${\sim}6\%$ utilization, consistent with the $9$--$12\%$
measured on pretrained Mamba. This is an empirical association under sampled readouts, not a
capacity bound for selective models.

\section{Capacity Staircases: Protocols and Full Results}
\label{app:staircase}

\paragraph{System identification.}
Student: $N{=}64$ poles, sequence length $L{=}512$, complex readout $c$
trained on fresh white-noise batches (batch $128$, $T{=}3000$ steps),
test NRMSE on $2048$ held-out sequences; poles frozen, so the setting is
exactly that of Proposition~2. Teacher: a random $k$-subset of the
student's own poles with coefficients drawn i.i.d.\ in an
\emph{orthonormal} basis of the subset span (the TM system of the
subset; this is the isotropic measure on the $k$-dimensional model
subspace and favors neither basis --- the subset span is identical
either way). GD runs use each variant's best stable step
$\eta=0.9/\sigma_{\max}$ of its empirical design Gram (the ``equal
freedom'' rule); Adam runs use the paper recipe ($4{\times}10^{-3}$).
$3$ seeds per cell; $13$ values of $k$.

\paragraph{System identification: remaining details.}
The readout is initialized at exactly $c{=}0$, which is also the
starting point assumed by the closed-form prediction below. Teacher
coefficients are complex standard normal (real and imaginary parts
i.i.d.\ $\mathcal N(0,1)$) expressed in the orthonormal basis of the
$k$-subset span, and the teacher kernel is rescaled so the target has
unit standard deviation on the test set, making NRMSE comparable across
$k$. Seeds $100/101/102$ select the poles and the $k$-subset; the
training stream uses an independent generator per (seed, $k$) so no
batch is shared between cells. Optimization is plain SGD or Adam as
stated, with no weight decay and no schedule. The two Gram estimates
serve different purposes and use different samples: the step-size rule
$\eta{=}0.9/\sigma_{\max}$ uses $256$ sequences, while the closed-form
prediction uses $1024$ fresh sequences in float64; final NRMSE is
measured on the $2048$ held-out sequences ($512$ of them for the
intermediate learning curves). The multi-delay probe below trains on
$8192$ sequences and tests on $1024$, with AdamW (weight decay $0.01$,
pole learning rate $0.25{\times}$ the base rate and no decay on poles),
a cosine schedule over the full run, and gradient-norm clipping at
$1.0$.

\paragraph{What the dashed prediction is, and is not.}
The dashed curves are the \emph{full} initial-error decomposition in
the Gram eigenbasis --- the expression above, evaluated mode by mode
over the whole spectrum. They are not the thresholded count
$k_{\mathrm{acc}}$; that count is a separate scalar summary of the same
spectrum, reported because it is interpretable, not because it is what
is plotted. One convention deserves an explicit note. Proposition~2
states the per-step contraction as $(1-\eta\sigma_i)$ under the loss
$\tfrac12\|\cdot\|^2$, whereas the implementation uses the mean squared
error without the factor $\tfrac12$; the per-step factor is therefore
$(1-2\eta\sigma_i)$. The exact count is
$\#\{i:|1-2\eta\sigma_i|^T\le\delta\}$; the stored
$\sigma_i\ge1/(2\eta T)$ field is a small-step heuristic and is
not substituted for this exact definition.

\paragraph{The prediction.}
For a realizable target and frozen poles, gradient descent on the
squared loss contracts the residual along each Gram eigendirection
$\sigma_i$ by $(1-2\eta\sigma_i)$ per step, so the fixed-design squared residual after $T$
steps is
$1-\sum_i\bigl(1-(1-2\eta\sigma_i)^{2T}\bigr)q_i^2/\sigma_i$
with $q$ the target's eigenbasis coefficients --- computable from the
empirical Gram \emph{before training}. Table~\ref{tab:app-staircase}
compares this prediction with the measurement at $k{=}64$ for all
eleven variants. Predictions track the nonzero residuals; near the
numerical floor, stochastic training and finite-precision computation
produce visible differences. Over the $429$ saved seed/configuration
pairs, mean absolute NRMSE disagreement is $7.33\times10^{-4}$ and
the maximum is $6.83\times10^{-3}$. This summarizes existing records
and does not turn the fixed-design formula into an exact SGD theorem.

\begin{table}[t]
\centering
{\scriptsize
\setlength{\tabcolsep}{2.2pt}
\begin{tabular}{lccccc}
\toprule
Variant & GD $k{=}16$ & GD $k{=}64$ & pred.\ $k{=}64$ & Adam $k{=}64$ & Delays \\
\midrule
raw, ring        & $0.300$ & $0.763$ & $0.763$ & $0.721$ & $8.3$ \\
raw, real axis   & $0.664$ & $0.903$ & $0.902$ & $0.881$ & $0.0$ \\
raw, S4D-Lin     & $0.003$ & $0.011$ & $0.010$ & $0.009$ & $19.3$ \\
raw, S4D-DFouT       & $0.162$ & $0.680$ & $0.681$ & ---     & $11.3$ \\
QR fp32, ring    & $0.001$ & $0.246$ & $0.246$ & ---     & $22.7$ \\
QR fp64, ring    & $0.000$ & $0.004$ & $0.004$ & ---     & $28.3$ \\
STU spectral     & $0.575$ & $0.734$ & $0.732$ & $0.733$ & $32.0$ \\
TM, ring         & $0.000$ & $0.001$ & $0.002$ & $0.001$ & $29.7$ \\
TM, real axis    & $0.000$ & $0.001$ & $0.000$ & $0.001$ & $3.0$ \\
TM, S4D-Lin      & $0.001$ & $0.001$ & $0.001$ & $0.001$ & $19.7$ \\
TM, S4D-DFouT        & $0.001$ & $0.001$ & $0.002$ & ---     & $32.0$ \\
\bottomrule
\end{tabular}
}
\caption{Full staircase results at $N{=}64$ ($3$ seeds; means).
SysID: test NRMSE under GD at the per-variant best stable step;
``pred.''\ is the closed-form residual above, computed before training.
Adam: paper recipe. Delays: solved ($\mathrm{NRMSE}<0.5$) of $32$ lags,
full nonlinear model. Extras rows (S4D-DFouT, QR) ran GD only.}
\label{tab:app-staircase}
\end{table}

\paragraph{Reading the table.}
Three points beyond the main text. (i)~fp32 QR is fine at small $k$ and
breaks exactly on the hardest targets ($0.246$ at $k{=}64$, predicted
$0.246$): at $\kappa\sim10^{13}$ the factorization itself, not only its
gradients, loses accuracy. (ii)~The STU spectral basis
\citep{agarwal2023spectral} is orthonormal (its accessible capacity is
all of $64$) yet fails at every $k$ including $k{=}1$ ($0.15$): its
error is approximation error --- rational targets lie outside its span
--- and the same formula predicts it, because the formula prices
unreachable \emph{and} unrepresentable energy alike. Conversely it
solves all $32$ delays (its design span) where TM-on-real-poles cannot
($3.0$): span and conditioning are independent failure axes, and each
basis fails on exactly the axis the theory assigns it. (iii)~TM rows sit
at the numerical floor everywhere their span permits.

\paragraph{Teacher-draw ablation.}
Drawing teacher coefficients i.i.d.\ on the \emph{raw} atoms instead
(the collapse-biased measure: random mixtures of coherent atoms
concentrate on the dominant directions) makes the task easy for every
bank at every $k$ --- no staircase --- yet TM still wins by
$30$--$50\times$ (ring: ${\approx}0.01$ vs.\ ${\approx}0.0003$ NRMSE)
and the real-axis gap remains ($0.008$ vs.\ $10^{-5}$): even under the
prior most favorable to the collapsed bank, orthonormalization is
never worse and usually decisively better.

\paragraph{Multi-delay protocol.}
Input: white noise, $L{=}512$; target: $k$ channels, channel $j$ the
input delayed by $d_j$, lags equally spaced in $[8,200]$. Full model
($2$ layers, width $128$, $N{=}64$, GLU/GELU blocks as in the main
recipe), $15$ epochs, MSE; per-lag NRMSE evaluated on $t\ge d_j$;
``solved'' means NRMSE $<0.5$. $3$ seeds.

\paragraph{Training under a budget.}
psMNIST uses batch $64$, seeds $100$--$102$, and budgets
$\{3,6,12,25\}$, with test scored at the best validation epoch
within each budget. Raw ring accuracies are
$90.88/94.69/96.29/96.79$; TM ring gives
$96.33/97.17/97.50/97.63$. The $25$-epoch points also use validation-selected records.
The paired gaps are $5.46/2.48/1.21/0.84$ points. This empirical trend
is consistent with longer optimization budgets; it is not a
fixed-Hessian theorem for the nonlinear network. Main-paper Table~2
uses the separate five-seed, batch-$128$ psMNIST protocol.

\paragraph{The solved-delay threshold is not a tuning knob.}
A delay counts as solved when its NRMSE falls below $0.5$. Recomputing
the same stored per-lag residuals at other thresholds leaves every
comparison intact (Table~\ref{tab:app-thr}): TM on ring poles dominates
the raw ring bank by $56$ points at the strictest threshold and by $67$
at the loosest, the real-axis bank solves nothing anywhere, and TM on
S4D-Lin poles tracks raw S4D-Lin throughout. The $0.5$ column
reproduces the Delays entries of main-paper Table~1.

\begin{table}[t]
\centering
{\small
\setlength{\tabcolsep}{4.5pt}
\begin{tabular}{lrrrrr}
\toprule
Variant & $0.3$ & $0.4$ & $0.5$ & $0.6$ & $0.7$ \\
\midrule
Szeg\H{o}, ring     & $20.8$ & $22.9$ & $26.0$ & $29.2$ & $33.3$ \\
TM, ring            & $77.1$ & $84.4$ & $92.7$ & $96.9$ & $100.0$ \\
Szeg\H{o}, S4D-Lin  & $20.8$ & $44.8$ & $60.4$ & $75.0$ & $90.6$ \\
TM, S4D-Lin         & $20.8$ & $43.8$ & $61.5$ & $76.0$ & $92.7$ \\
Szeg\H{o}, real     & $0.0$  & $0.0$  & $0.0$  & $0.0$  & $0.0$ \\
TM, real            & $9.4$  & $9.4$  & $9.4$  & $12.5$ & $17.7$ \\
\bottomrule
\end{tabular}
}
\caption{Percentage of the $32$ delays solved at $k{=}32$ under
different NRMSE thresholds ($3$ seeds, mean). The ranking, and the
size of the TM--raw gap on ring poles, are stable across the range;
$0.5$ is the value reported in the main text.}
\label{tab:app-thr}
\end{table}

\section{Remedy Panorama: Details}
\label{app:opt}

\paragraph{Per-row protocols (Table~1 of the main text).}
SysID and Delay columns: this appendix, above. psMNIST: main recipe
($4{\times}128$, $N{=}64$, $25$ epochs); sCIFAR: main recipe
($6{\times}384$, $100$ epochs); five seeds except three for QR,
inverse-Gram, and sCIFAR spectral filters. Ring, S4D-Lin,
QR, Muon, Gram, and TM cells are the same runs as the corresponding
main-text tables. Real-axis rows: phases zero, with magnitudes given by the
real-pole initialization in the implementation; psMNIST
$94.55{\pm}0.28$ vs.\ TM-on-the-same-poles $97.11{\pm}0.23$; SC35
$84.20{\pm}2.42$ vs.\ $90.74{\pm}0.43$ ($3$ seeds); sCIFAR at the
$40$-epoch protocol $73.64{\pm}0.77$ vs.\ $78.77{\pm}1.02$ ($5$ seeds;
a single $100$-epoch check run gives $74.3$, consistent). S4D-DFouT rows:
equal-angle placement at radius $0.9$; psMNIST $96.31{\pm}0.11$, and
orthogonalizing the same poles (TM) gives $97.51{\pm}0.16$; like the
real-axis row above, the sCIFAR S4D-DFouT cell uses the $40$-epoch
protocol ($76.34{\pm}0.68$, $5$ seeds). STU row:
the fixed spectral filter bank of \citet{agarwal2023spectral} --- the
top-$64$ eigenvectors of the Hankel matrix
$Z_{ij}=2/\bigl((i{+}j)^3-(i{+}j)\bigr)$ on the sequence window --- in
place of the kernel basis, all else identical; its Gram is the identity
by construction (measured condition number $1.000003$); psMNIST
$97.70{\pm}0.13$ ($5$ seeds), sCIFAR $79.97{\pm}0.34$ ($3$ seeds).

\paragraph{Paired statistics for main-paper Table~1.}
Table~1 of the main text reports mean${\pm}$std per cell. That summary
discards the fact that the comparison is \emph{matched}: every remedy
was run on the same seed list as the raw ring bank, so data order and
initialization draws coincide and the per-seed difference cancels the
shared noise. Table~\ref{tab:app-paired} recomputes every cell from the
stored per-run records and reports the paired difference against the
raw ring bank with a bootstrap $95\%$ confidence interval ($10^4$
resamples), the same procedure used for the paired claims in the main
text. All $22$ cell means reproduce the published values.

\begin{table}[t]
\centering
{\scriptsize
\setlength{\tabcolsep}{2.6pt}
\begin{tabular}{lcc@{\qquad}cc}
\toprule
& \multicolumn{2}{c}{psMNIST} & \multicolumn{2}{c}{sCIFAR} \\
\cmidrule(lr){2-3}\cmidrule(lr){4-5}
Method & $\Delta$ & $95\%$ CI & $\Delta$ & $95\%$ CI \\
\midrule
Szeg\H{o}, real axis & $-2.01$ & $[-2.30,-1.66]$ & \multicolumn{2}{c}{$\ddagger$} \\
Szeg\H{o}, S4D-Lin   & $+1.10$ & $[+0.81,+1.45]$ & $+3.15$ & $[+1.92,+4.38]$ \\
Szeg\H{o}, S4D-DFouT & $-0.25$ & $[-0.50,+0.01]$ & \multicolumn{2}{c}{$\ddagger$} \\
QR, fp32             & $+1.11$ & $[+0.83,+1.44]$ & $+3.42$ & $[+0.75,+5.19]$ \\
QR, fp64             & $+1.18$ & $[+1.08,+1.27]$ & $+4.19$ & $[+2.65,+5.19]$ \\
Muon, raw bank       & $+0.83$ & $[+0.56,+1.09]$ & $+4.26$ & $[+3.73,+4.83]$ \\
Inverse-Gram         & $+0.41$ & $[+0.19,+0.72]$ & $+0.87$ & $[-0.09,+1.37]$ \\
Spectral filters     & $+1.14$ & $[+0.98,+1.36]$ & \multicolumn{2}{c}{$\dagger$} \\
TM                   & $+0.98$ & $[+0.66,+1.34]$ & $+3.82$ & $[+2.66,+5.16]$ \\
TM+Muon              & $+1.11$ & $[+0.87,+1.39]$ & $+5.26$ & $[+4.19,+6.44]$ \\
\bottomrule
\end{tabular}
}
\caption{Paired accuracy difference against the raw ring bank, in
points, with a $10^4$-resample bootstrap $95\%$ CI over matched seeds
($5$ seeds; $3$ for QR and inverse-Gram, whose intervals are
correspondingly coarser and should be read as indicative).
$\ddagger$: run under the
$40$-epoch sCIFAR protocol and therefore not seed-paired against the
$100$-epoch baseline; the real-axis row carries this marker in
main-paper Table~1 and the S4D-DFouT cell uses the same protocol.
$\dagger$: no paired interval is reported here for sCIFAR spectral
filters; its reported mean and standard deviation use three seeds.
An interval excluding zero is the significance criterion.}
\label{tab:app-paired}
\end{table}

Two comparisons are \emph{not} significant, and both are informative.
On psMNIST the S4D-DFouT placement is $-0.25$ with CI
$[-0.50,+0.01]$: repositioning the poles on the discrete Fourier
domain does not measurably help, consistent with its remaining
nonorthogonal. On sCIFAR inverse-Gram preconditioning is $+0.87$ with
CI $[-0.09,+1.37]$, so the exact-preconditioning row --- the
algebraic idealization of TM --- is the one remedy whose sCIFAR gain
cannot be distinguished from zero at $3$ seeds; its \emph{runtime}
failure is analyzed below. Among the other reported paired intervals, TM has an interval
excluding zero on both tasks. No claim is made for an omitted interval. The paired intervals also
narrow the comparisons the mean${\pm}$std presentation leaves
ambiguous: the direct paired TM+Muon-minus-Muon comparison gives $+0.29$
points on psMNIST (CI $[+0.19,+0.37]$) and $+1.00$ on sCIFAR
(CI $[+0.37,+1.64]$). These direct differences support complementarity;
overlap between separate mean intervals alone does not settle it.

\begin{figure}[t]
\centering
\includegraphics{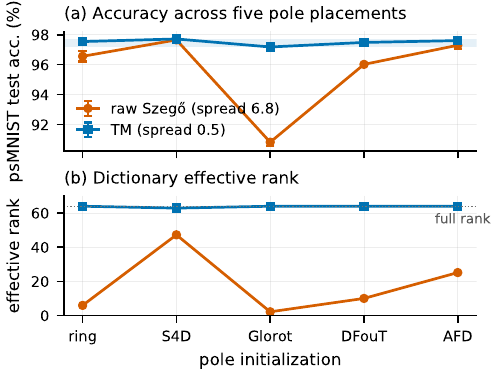}
\caption{TM removes the dependence on pole initialization (psMNIST, $5$
seeds). Across five placement schemes, raw Szeg\H{o} swings $6.8$
points (a) and $2$--$47$ in effective rank (b); TM holds within about $0.5$
points at full rank throughout.}
\label{fig:app-initrobust}
\end{figure}

\paragraph{Muon.}
Combined optimizer: Muon \citep{jordan2024muon,liu2025muon} on
all 2-D weight matrices (SSM mixing weights $C$, GLU projections), AdamW
elsewhere (poles, gains, norms, embeddings, head). Updates use
Newton--Schulz orthogonalization ($5$ steps) with the Moonlight RMS
rescaling $0.2\sqrt{\max(m,n)}$; Muon lr swept over
$\{2,4,8\}{\times}10^{-3}$ on validation ($8{\times}10^{-3}$ selected).
$5$ seeds throughout.

\paragraph{Exact Gram preconditioning.}
Motivated by verification item~4, we right-precondition each layer's
$\nabla C\leftarrow\nabla C\,(G+\lambda I)^{-1}$ with $G$ the current
Szeg\H{o} Gram (Lemma~1). A ridge sweep
$\lambda\in\{10^{-2},10^{-4},10^{-6},10^{-10}\}$ gives psMNIST
$96.98/96.86/96.79/72.60$: the closer the preconditioner gets to the
exact inverse, the worse training becomes --- at $\kappa\sim10^{13}$ the
near-null-space gradients amplify by ${\sim}10$ orders and global
clipping (at $1.0$) starves every other parameter. At the best ridge,
$3$ seeds give $96.78{\pm}0.49$ (float32 variant $96.56{\pm}0.54$) ---
no better than AdamW. Together with item~4: the TM basis \emph{is} the
exact preconditioner, obtained before the ill-conditioning
materializes; computing it at runtime from the ill-conditioned Gram is
untenable.

\paragraph{Differentiable QR.}
The \textsc{qr} variants orthogonalize the truncated atoms by QR inside
the forward pass (phases fixed so $\operatorname{diag}R>0$, matching the
TM convention), in fp32 or fp64 with a cast back. psMNIST ($25$ epochs,
poles nearly stationary): $97.48{\pm}0.01$ (fp32) and $97.55{\pm}0.28$
(fp64) vs.\ TM $97.54{\pm}0.11$ --- parity, as the mechanism view
predicts. sCIFAR ($100$ epochs, poles migrate): $84.55{\pm}1.63$ and
$85.33{\pm}0.66$ vs.\ TM $86.12{\pm}1.01$ --- the pole-Lipschitz blow-up
of the QR basis map (verification item~3) becomes an accuracy gap once
training must differentiate through it repeatedly. Wall-clock is
indistinguishable from TM at $N{=}64$.

\section{The Two-Point Probe Rule}
\label{app:probe}

\paragraph{Protocol (development-set heuristic).}
Train the \emph{raw} (Szeg\H{o}+ring) model at $N_{\mathrm{lo}}=N/8$
($N/2$ for sCIFAR, SC35 and enwik8) and
at the working size $N$ on the training split, compare validation
accuracy (never test). Call ``helps'' if
$\Delta=\mathrm{val}(N)-\mathrm{val}(N_{\mathrm{lo}})>\epsilon$ with
$\epsilon=0.5$ points; call ``neutral/hurts'' if $\Delta\le\epsilon$;
\emph{abstain} if $|\Delta|\le2\sigma_\Delta$, where $\sigma_\Delta$ is
the seed standard error of the probe difference. The threshold and
gate were chosen during the study, not pre-registered. enwik8 has
one seed, so no seed-based confidence interval is claimed for it.

\begin{table}[t]
\centering
{\small
\setlength{\tabcolsep}{3pt}
\begin{tabular}{lrrrl}
\toprule
Task & probe & $2\sigma$ & actual & verdict \\
\midrule
sCIFAR   & $+5.1$ & $1.7$ & $+3.8^{*}$ & helps\,$\to$\,helps \checkmark \\
SC35     & $+9.1$ & $3.4$ & $+5.0^{*}$ & helps\,$\to$\,helps \checkmark \\
psMNIST  & $+1.2$ & $0.5$ & $+1.0^{*}$ & helps\,$\to$\,helps \checkmark \\
sMNIST   & $+0.2$ & $0.1$ & $+0.1^{*}$ & neutral\,$\to$\,neutral \checkmark \\
IMDB     & $-0.9$ & $0.7$ & $-11.3^{*}$ & hurts\,$\to$\,hurts \checkmark \\
enwik8   & $-0.7$ & --- & $-4.4$ & hurts\,$\to$\,hurts \checkmark \\
\midrule
Heartbeat    & $+0.0$ & $3.2$ & $+1.5$ & no call \\
SCP1         & $+0.8$ & $1.5$ & $+2.9$ & no call \\
SCP2         & $+4.0$ & $4.9$ & $+2.1$ & no call \\
Ethanol      & $+1.5$ & $5.4$ & $-0.5$ & no call \\
MotorImagery & $-0.7$ & $2.8$ & $+0.6$ & no call \\
PEMS-SF      & $+0.0$ & $4.4$ & $-3.7^{*}$ & no call \\
EigenWorms   & $+6.7$ & $8.2$ & $-2.4$ & no call \\
\bottomrule
\end{tabular}
}
\caption{Development-set probe table. Probe: raw-bank $\Delta$val from $N_{\mathrm{lo}}$
to $N{=}64$ (accuracy points; enwik8 in bpb$\times10^2$, sign aligned so
$+$ = capacity-starved). Actual: seed-paired test effect of TM at
$N{=}64$ ($^*$: $95\%$ CI excludes $0$; no CI for single-seed
enwik8). The $6/6$ calls are in-sample.
Abstentions occur exactly on the $128$--$561$-sequence datasets, where
$5$-seed actual effects are themselves inside noise.}
\label{tab:app-probe}
\end{table}

Table~\ref{tab:app-probe} gives all $13$ tasks. Two observations. First,
both harmful calls are quantitatively sharp (IMDB and enwik8 probes are
small but exceed their noise; the realized harm is much larger --- the
probe detects the \emph{regime}, not the effect size). Second, the
abstentions are not evasions: on the micro-UEA datasets the naive
(threshold-free) rule would go $3/7$, and the one significant effect
there (PEMS-SF, $-3.7$) hides behind a $+0.0$ probe --- the no-call zone
is what prevents a confident wrong answer. A practitioner with a
few-hundred-sequence dataset should treat $N$-selection, not
orthogonalization-at-full-$N$, as the first knob
(Section~\ref{app:nselect}).

\paragraph{What the development-set score establishes.}
The six calls cover six of thirteen tasks used during development.
Because the rule was formed during the study, a binomial test treating
these as independent held-out predictions is not justified. A threshold
sweep from $0.3$ to $0.7$ leaves the original labels unchanged, but this
sensitivity analysis is not an independent validation.

\paragraph{New-task validation.}
The unchanged rule was fixed before running sequential Fashion-MNIST
and its permuted version. Both use ring poles, $N=8$ and $64$, the
psMNIST recipe (four layers of width $128$, $25$ epochs, batch $128$,
AdamW $4\times10^{-3}$, seeds $100$--$104$), normalization
$(x-0.2860)/0.3530$, and permutation seed $92$ for the permuted task.
The validation probe is $+1.43$ ($2\sigma=0.60$) and $+0.57$
($2\sigma=0.33$), respectively, so neither abstains and both predict
helps. The paired test effects are $+0.07$ $[-0.17,0.30]$ (neutral,
miss) and $+0.59$ $[0.32,0.79]$ (helps, hit), with $3/5$ and $5/5$
positive seed pairs. Only this $1/2$ score is out of sample. The
permuted-task hit is close to the fixed $0.5$-point threshold on both
probe and outcome; the rule remains a screening heuristic.

\section{Layerwise TM Intervention}
\label{app:layerwise}
A fixed plan compared all-raw, all-TM and TM in exactly one of
four layers on psMNIST (ring poles, $N=64$, width $128$, AdamW
$4\times10^{-3}$, dropout $0.1$, pole learning-rate factor $0.25$).
Budget A used three epochs, batch $64$, seeds $100$--$102$;
budget B used $25$ epochs, batch $128$, seeds $100$--$104$.
All-raw and all-TM were rerun in the same batch. Every variant,
layer, seed and budget is included; test is scored at best validation.

\begin{table}[t]
\centering
\begin{tabular}{lrr}
\toprule
Variant & 3 epochs & 25 epochs \\
\midrule
All raw & $90.88\pm2.58$ & $96.75\pm0.28$ \\
All TM  & $96.33\pm0.21$ & $97.59\pm0.15$ \\
TM L0   & $94.08\pm0.61$ & $96.95\pm0.25$ \\
TM L1   & $94.15\pm0.67$ & $97.14\pm0.24$ \\
TM L2   & $93.41\pm0.43$ & $97.09\pm0.12$ \\
TM L3   & $93.68\pm0.41$ & $96.86\pm0.21$ \\
\bottomrule
\end{tabular}
\caption{Layerwise intervention on psMNIST. Test accuracy
at best validation (mean$\pm$sample standard deviation, \%).}
\label{tab:app-layerwise}
\end{table}

Paired gains for L0--L3 are $3.20/3.27/2.54/2.80$ points
at three epochs and $0.20/0.39/0.34/0.11$ at $25$ epochs.
Positive pairs are $12/12$ and $19/20$; L3, seed $100$ is the
one negative long-budget pair ($-0.15$). Final Gram effective
rank is $64$ in the intervened layer and about $5.3$--$6.4$
in raw layers. Gains are not an additive law across layers.
The experiment is empirical evidence on one task, outside
the fixed-pole linear-readout theorem.

\section{Order Selection: Choosing $N$ on Validation}
\label{app:nselect}

\begin{figure*}[t]
\centering
\includegraphics{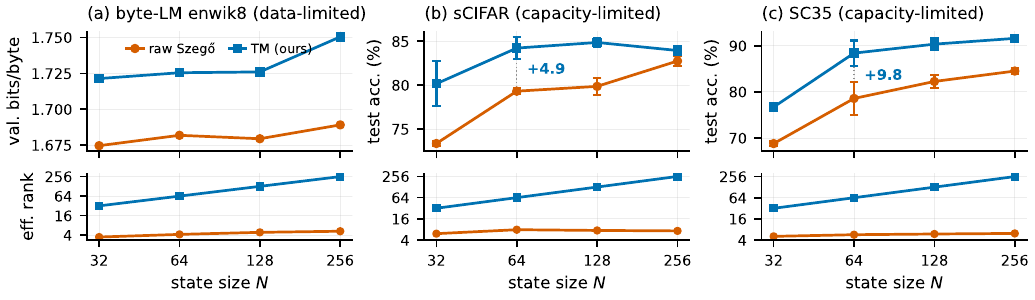}
\caption{Conditioning is a capacity knob whose sign flips with the data
regime (top: performance across $N$; bottom: effective rank of the same
runs). (a)~Data-limited byte-LM: restoring the rank \emph{hurts}, and
the gap grows with $N$. (b,c)~Capacity-limited perception: restoring
the rank \emph{helps}, and accuracy keeps rising with $N$ only for TM.}
\label{fig:app-knob}
\end{figure*}

The full $N$-sweep referenced from the main text's capacity-knob
discussion is Figure~\ref{fig:app-knob}. The IMDB grid (main recipe,
$5$ seeds, both bases):

\begin{table}[h]
\centering
{\small
\setlength{\tabcolsep}{4pt}
\begin{tabular}{rcccc}
\toprule
 & \multicolumn{2}{c}{Szeg\H{o}+ring} & \multicolumn{2}{c}{TM+ring} \\
\cmidrule(lr){2-3}\cmidrule(lr){4-5}
$N$ & val & test & val & test \\
\midrule
$4$ & $\mathbf{88.95}$ & $87.41{\pm}0.71$ & $\mathbf{88.82}$ & $87.04{\pm}0.65$ \\
$8$ & $88.70$ & $86.87{\pm}0.41$ & $87.58$ & $85.76{\pm}0.53$ \\
$16$ & $88.58$ & $86.65{\pm}0.72$ & $85.99$ & $84.36{\pm}0.74$ \\
$32$ & $88.03$ & $86.56{\pm}0.61$ & $82.11$ & $80.42{\pm}1.68$ \\
$64$ & $87.82$ & $86.59{\pm}0.54$ & $76.96$ & $75.31{\pm}2.12$ \\
\bottomrule
\end{tabular}
}
\caption{IMDB $N$-grid, both bases ($5$ seeds throughout). Validation
selects $N{=}4$ for both, and the selected optima tie
($87.4$ vs.\ $87.0$, within noise). The contrast is the \emph{gain} of
the knob: across the same $16\times$ range of $N$, raw validation moves
$1.1$ points (its effective capacity is pinned near $5$ regardless of
nominal $N$) while TM moves $11.9$ --- capacity is real, controllable,
and, on data-limited text, best set small.}
\label{tab:app-ngrid}
\end{table}

Applied to the capacity grids of main-paper Figure~5, the same rule
selects $N{=}128$ on sCIFAR and $N{=}256$ on SC35: validation moves $N$
\emph{down} only on small-data text. For the raw bank $N$ is barely a
knob ($86.87{\pm}0.41$ at $N{=}8$ vs.\ $86.59{\pm}0.54$ at $N{=}64$):
its effective capacity is pinned near six directions regardless of the
nominal $N$. An \emph{energy-threshold} rule fails everywhere: greedy
AFD needs $50$--$64$ of $64$ modes for $90\%$ kernel energy on every
task, because collapse is a coherence phenomenon --- near-parallel atoms
each still carry energy. A dropout-$0.3$ ablation at $N{=}64$ reaches
only $77.70{\pm}1.28$ on IMDB: generic regularization does not
substitute for the right capacity either.

\section{UEA Multivariate Time Series}
\label{app:uea}

\begin{table}[t]
\centering
{\small
\setlength{\tabcolsep}{2.2pt}
\begin{tabular}{lccccccc}
\toprule
 & Heart. & SCP1 & SCP2 & Ethan. & Motor & Worms & Avg \\
 & {\scriptsize 405} & {\scriptsize 896} & {\scriptsize 1152} & {\scriptsize 1751} & {\scriptsize 3000} & {\scriptsize 17984} & \\
\midrule
\multicolumn{8}{l}{\emph{Published (different protocol; reference only)}} \\
Mamba      & 76.2 & 80.7 & 48.2 & 27.9 & 47.7 & 70.9 & 58.6 \\
LRU        & 78.4 & 82.6 & 51.2 & 21.5 & 48.4 & \textbf{87.8} & 61.7 \\
S5         & 77.7 & \textbf{89.9} & 50.5 & 24.1 & 47.7 & 81.1 & 61.8 \\
LinOSS-IM  & 75.8 & 87.8 & \textbf{58.2} & \textbf{29.9} & \textbf{60.0} & \textbf{95.0} & \textbf{67.8} \\
\midrule
\multicolumn{8}{l}{\emph{Ours (uniform recipe, $5$ seeds)}} \\
Szeg\H{o}+ring & 72.8 & 80.9 & 51.7 & 27.7 & 52.6 & 79.4 & 60.8 \\
TM+ring        & 74.2 & 83.8 & 53.8 & 27.2 & 53.2 & 76.9 & \textbf{61.5} \\
Szeg\H{o}+S4D  & 70.2 & 84.0 & 55.1 & 27.9 & 51.0 & 71.0 & 59.9 \\
TM+S4D         & 71.1 & 86.1 & 55.0 & 26.9 & 50.6 & 75.7 & 60.9 \\
\bottomrule
\end{tabular}
}
\caption{UEA test accuracy (\%, mean$\pm$std over $5$ seeds), datasets
in increasing sequence length. \emph{Upper block}: published numbers for
orientation only --- a different re-split with per-model tuning
\citep{walker2024log,rusch2025oscillatory}, \emph{not} head-to-head.
\emph{Lower block}: our uniform small-budget recipe (archive
train/test split).}
\label{tab:app-uea}
\end{table}

Mechanism: the raw dictionary collapses to ${\sim}4.8/64$ on every
dataset, independent of length ($405\to17{,}984$); TM restores the full
$64$ throughout. Accuracy follows the capacity duality only
directionally: at $5$ seeds the individual effects are inside noise
(these datasets have $128$--$561$ training sequences --- the probe
rule's no-call zone, Section~\ref{app:probe}), positive on mid-length
tasks, and significantly negative only on the $963$-channel PEMS-SF
($74.3$ vs.\ $78.0$; excluded from the benchmark average as it is not
part of the \citealp{walker2024log} suite, reported so the selection
is not a cherry-pick). Scaling the two largest directional wins (SCP2,
MotorImagery) to $N\in\{128,256\}$ does not grow the margin: with a few
hundred sequences these sit at the data-limited end, exactly as the
byte-LM analysis predicts.

\section{Scale: Sequential ImageNet-32}
\label{app:imagenet32}

Every benchmark in the main text has at most $10^5$ training sequences.
To check that the diagnosis is not an artefact of small data we ran the
same controlled comparison on sequential ImageNet-32
\citep{chrabaszcz2017downsampled}: $1{,}281{,}167$ training images
flattened to length-$1024$ RGB sequences, $1000$ classes, $6$ layers of
width $384$, $N{=}64$, pole learning-rate factor $0.25$, batch $128$,
AdamW with a cosine schedule matched to the budget. Because a single
run costs ${\approx}9$ GPU-hours we report one seed per cell; the
accuracy differences below should be read as indicative, the rank
measurements as exact.

\begin{figure*}[t]
\centering
\includegraphics[width=0.96\textwidth]{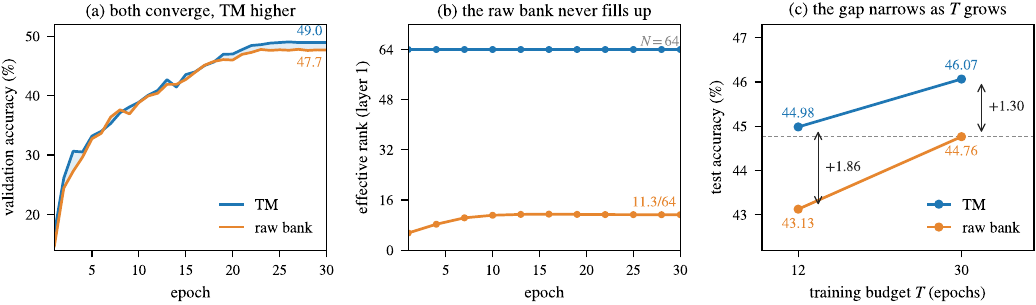}
\caption{Sequential ImageNet-32, $N{=}64$, one seed.
(a)~Validation trajectories of the $30$-epoch run; both bases converge
and TM stays above throughout (shaded).
(b)~Effective rank of the first layer over the same run: the raw bank
climbs from $5.5$ and saturates at $11.3/64$, while the TM bank is
orthonormal by construction at every step.
(c)~Test accuracy at two budgets, each trained with its own cosine
schedule. The margin shrinks from $+1.86$ to $+1.30$ as the budget
grows, and TM at $T{=}12$ still exceeds the raw bank at $T{=}30$
(dashed).}
\label{fig:imagenet32}
\end{figure*}

\paragraph{Collapse persists at scale.}
The rank measurement is unambiguous
(Figure~\ref{fig:imagenet32}b). After $30$ epochs over $1.28$M images
the raw bank's first layer uses $11.3$ of its $64$ modes; per layer the
final effective ranks are $11.3, 19.6, 21.2, 27.9, 30.8, 44.3$, so even
the least collapsed layer leaves a third of the bank unused. The TM
bank sits at $64/64$ in every layer at every checkpoint. Neither $1000$
classes nor $10^6$ sequences is enough to make gradient descent
un-collapse a raw dictionary.

\paragraph{The margin is real but modest, and it shrinks with budget.}
At $T{=}12$ the raw bank reaches $43.13\%$ test and TM $44.98\%$
($+1.86$); at $T{=}30$, $44.76\%$ and $46.07\%$ ($+1.30$). This is the
smallest margin we report on a perceptual task, and we flag the
direction of travel rather than hide it: the advantage narrows as
training lengthens. This is consistent with, but not a test of, the fixed-pole
contraction analysis: a longer budget can reduce slowly contracting
error components. Learned-pole nonlinear models lie outside the theorem. The rank trace corroborates it independently: over
the same budget increase the raw first-layer rank rises from $8.8$ to
$11.3$ and its last layer from $27.2$ to $44.3$, i.e.\ training does
recover part of the deficit when given more time --- just never enough
to approach $N$. Two budget points on one dataset cannot establish a
$T$-dependence law; we report the agreement as consistent with the
proposition, not as a test of it.

\paragraph{The budget reading.}
The same numbers admit a cheaper statement that does not depend on
converged margins: TM at $T{=}12$ ($44.98$) already exceeds the raw
bank at $T{=}30$ ($44.76$), so on this task orthonormalizing the bank
buys the accuracy of a $2.5\times$ longer run at no parameter cost.

\section{Compression Details}
\label{app:compress}

\begin{figure}[t]
\centering
\includegraphics{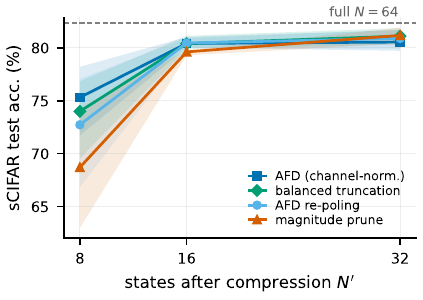}
\caption{Post-hoc compression of trained sCIFAR layers ($64\to N'$
states; mean of $3$ checkpoints, band = range, identical refit and one
finetuning epoch).}
\label{fig:app-compress}
\end{figure}

Stochastic-AFD selection \citep{qian2020sparse} runs over the
analytic extensions of the $H$ real kernels with a $32{\times}128$ polar
grid ($r\le0.995$), pre-orthogonalized greedy scoring, early stopping,
and deduplication; the channel-normalized variant weights each kernel by
its channel norm. $C$ is refit by ridge least squares
($10^{-6}$ relative). \emph{Balanced truncation} \citep{ezoe2024model}
uses closed-form
Gramians of the diagonal realization, square-root balancing, truncation
to the $N'$ largest Hankel singular values, and re-diagonalization;
\emph{magnitude pruning} keeps the $N'$ modes with largest
$\sum_h|C_{hn}|^2\|b_n\|^2$. All methods share the identical refit and
one finetuning epoch. Figure~\ref{fig:app-compress} shows the full $N'$
sweep; the advantage of re-selection concentrates at aggressive
compression ($N'{=}8$: AFD-norm $75.3$, BT $74.0$, AFD $72.7$, prune
$68.7$; all within ${\sim}1$ point by $N'{\ge}16$). Without finetuning,
AFD re-poling retains $44\%$ vs.\ $22\%$ for pruning at $N'{=}8$. On a
near-ceiling task (sMNIST) pruning already suffices --- re-poling
matters when the kernels genuinely use the dictionary.

\section{Efficiency}
\label{app:eff}

\begin{table}[h]
\centering
{\small
\setlength{\tabcolsep}{3.4pt}
\begin{tabular}{lcccccc}
\toprule
 & \multicolumn{3}{c}{$L{=}4096$, $N{=}64$} & \multicolumn{3}{c}{$L{=}16384$, $N{=}64$} \\
\cmidrule(lr){2-4}\cmidrule(lr){5-7}
 & fwd & fwd{+}bwd & mem & fwd & fwd{+}bwd & mem \\
\midrule
Szeg\H{o} (raw) & $5.29$ & $14.9$ & $1888$ & $21.4$ & $55.0$ & $7357$ \\
TM (ours)       & $5.41$ & $15.4$ & $1932$ & $22.9$ & $57.2$ & $7533$ \\
QR              & $6.00$ & $15.6$ & $1890$ & $24.4$ & $58.3$ & $7365$ \\
\bottomrule
\end{tabular}
}
\caption{Overhead of the TM construction (one layer, batch $32$, width
$256$, H100, fp32/tf32; ms per call / peak MB).}
\label{tab:app-eff}
\end{table}

TM costs ${\le}7\%$ forward and ${\le}4\%$ forward{+}backward over the
raw construction with ${\le}2.5\%$ extra memory, paid only while poles
train. Percentages are the ratio of the medians over repeated calls at
the single configuration in the table (one layer, batch $32$, width
$256$, H100, fp32/tf32); we did not sweep hardware, width, or batch
size, so they should be read as one measured point rather than a
general figure.

\paragraph{No learned parameters is not the same as no runtime cost.}
The construction adds no trainable tensor, but it is not free at
inference, and the cost depends on which realization is deployed. With
distinct poles one can precompute $R$ once and fold it into the
readout as $CR^{-\top}$ (Section~\ref{app:deploy}); the deployed model
is then an ordinary diagonal SSM with $N$ complex states and the TM
overhead is genuinely zero. When that conversion is ill conditioned, or
when poles coincide, the all-pass cascade is used instead: it is exact
in both regimes but carries $2N$ complex states and one tap per stage,
i.e.\ roughly twice the recurrent state of the raw diagonal recurrence
at the same $N$. We report the streaming numbers under that convention
and make no claim of parity in state count for the cascade route.

\paragraph{Measured stepwise inference cost.}
Table~\ref{tab:app-stream} quantifies the preceding paragraph. Both
routes are run one token at a time with no FFT and no sequence-level
parallelism --- the deployment regime, not the training regime.

\begin{table}[h]
\centering
{\small
\setlength{\tabcolsep}{3.2pt}
\begin{tabular}{lccccc}
\toprule
$N$ & route & states/ch & ms/token & tok/s & peak MB \\
\midrule
$64$  & converted & $64$  & $0.070$ & $14266$ & $76$ \\
$64$  & cascade   & $128$ & $0.155$ & $6433$  & $112$ \\
\midrule
$128$ & converted & $128$ & $0.070$ & $14236$ & $104$ \\
$128$ & cascade   & $256$ & $0.156$ & $6405$  & $144$ \\
\midrule
$256$ & converted & $256$ & $0.070$ & $14185$ & $129$ \\
$256$ & cascade   & $512$ & $0.225$ & $4450$  & $209$ \\
\bottomrule
\end{tabular}
}
\caption{Stepwise (streaming) inference, batch $32$, width $256$,
$512$ tokens, complex64 on one H100. ``converted'' is the diagonal
recurrence a well-conditioned TM checkpoint deploys as after folding
$R^{-\top}$ into the readout; ``cascade'' is the all-pass fallback.}
\label{tab:app-stream}
\end{table}

Two of these observations are properties of the realization; the third
is a property of the software. The converted route executes the same
diagonal recurrence as the raw model, so its zero overhead holds by
construction; the measurement (flat at $0.070$\,ms per token across
$N$, where a single step is launch-bound rather than arithmetic-bound)
merely confirms it. The cascade's $2N$ states and $O(N)$ work per step
are likewise architectural. Its wall-clock multiplier is not: the
measured $2.2\times$ at $N{\le}128$ and $3.2\times$ at $N{=}256$ (with
$1.5$--$1.6\times$ peak memory) exceeds the $2\times$ state ratio
because each cascade step issues more elementwise kernels, and both
routes here are unfused PyTorch loops --- a fused kernel would change
this constant, so it should be read as an upper bound for this
software stack rather than a property of the construction. The
invariant conclusion is the one stated above: conversion is the
deployment path whenever $\kappa(R)$ permits it, and the cascade is
the exact fallback that buys correctness at repeated or clustered
poles for a constant factor.

\section{Negative Results: LRA Reasoning Tasks}
\label{app:lra}

We evaluated ListOps ($L{=}1024$, $10$-way) and Pathfinder-32 under two
recipes: the uniform recipe ($2$ seeds) and a strengthened one ($8$
layers, no dropout, lr $8{\times}10^{-3}$, $60$ epochs; Pathfinder:
$d{=}192$, $100$ epochs). On ListOps TM is neutral within noise under
both (uniform $29.9\to26.2$; strengthened: Szeg\H{o}
$26.8{\pm}2.4$\,/\,$28.4{\pm}3.3$ vs.\ TM
$25.0{\pm}0.8$\,/\,$27.0{\pm}2.4$, ring\,/\,S4D-Lin). On Pathfinder TM
\emph{hurts}, reproducibly ($58.9\to52.4$ and $57.6\to48.5$): a third
instance --- with byte-level IMDB and enwik8 --- of the data-limited
side of the capacity knob. Two attributions we explicitly do \emph{not}
make: the absolute accuracies sit far below published pipelines (S5
${\sim}62$\,/\,${\sim}95$; \citealp{smith2023simplified}) because those are
bidirectional, batch-normalized, and long-scheduled --- architecture and
budget features orthogonal to the kernel basis, applied equally to every
variant here --- so the gap is neither evidence about dictionary
conditioning nor a ``model-class'' verdict on diagonal SSMs.

\section{Synthetic Study: When Placement Helps}
\label{app:synthetic}

To isolate the regimes of Proposition~A1 we use a controlled denoising
task: inputs are sums of three sinusoids in two narrow bands plus
unit-variance noise ($L{=}512$); the target is the clean signal. Here
the optimal solution is a band-pass filter --- resonant structure that
pole selection can capture from the ensemble autocorrelation. Test MSE
($2{\times}64$, $N{=}32$, $3$ seeds): Szeg\H{o}+ring $0.347{\pm}0.007$;
Szeg\H{o}+S4D-Lin $0.301{\pm}0.005$; TM+ring $0.263{\pm}0.004$;
Szeg\H{o}+AFD $0.244{\pm}0.007$; TM+AFD $\mathbf{0.237{\pm}0.002}$.
Orthogonalization ($-24\%$) and informed placement ($-30\%$) are real
and complementary in the resonant regime, combining to $-32\%$. On a
stationary-like ensemble the placement effect disappears (AFD does not
beat random under TM on sMNIST), as Proposition~A1 predicts, while the
orthogonalization effect persists --- the division of labor behind the
main paper's focus on TM with random (or frozen) poles.

\section{Experimental Details}
\label{app:details}

\paragraph{Data.}
sMNIST/psMNIST: MNIST \citep{lecun1998gradient}, $28{\times}28$
grayscale flattened to $L{=}784$ (one fixed permutation). sCIFAR:
CIFAR-10 \citep{krizhevsky2009learning} as an $L{=}1024$ RGB sequence,
per-channel normalized. Speech Commands \citep{warden2018speech}: all $35$
classes, raw $16$\,kHz waveforms, $L{=}16{,}000$, official test split.
IMDB: byte-level, $L{=}4096$, the configuration popularized by LRA
\citep{tay2020long}. enwik8 \citep{hutter2006human}: first $95$M bytes
train, last $5$M validation. UEA multivariate archive
\citep{bagnall2018uea}: the seven datasets of
Section~\ref{app:uea}, official archive train/test splits.

\paragraph{Models and optimization.}
Blocks: pre-LN $\to$ SSM FFT-convolution ($+$ learned skip $D$) $\to$
GELU $\to$ GLU $\to$ dropout $\to$ residual; mean pooling; linear head.
Sizes: $4{\times}128$ ($N{=}64$) except sCIFAR $6{\times}384$. AdamW,
lr $4{\times}10^{-3}$, wd $0.01$ on non-SSM parameters; poles at
$0.25\times$ lr, no decay ($1{\times}$ and $4{\times}$ in the ablation);
cosine schedule, one warmup epoch; clipping $1.0$; batch
$64/128/64/32/32$ and epochs $20/25/100/12/25$ for
sMNIST/psMNIST/sCIFAR/SC35/IMDB. Poles: ring init
$|\lambda|^2\sim\mathrm{Unif}[0.4^2,0.99^2]$, phase
$\mathrm{Unif}[0,\pi)$; S4D-Lin init
$\lambda_n=\exp(\Delta_n(-\tfrac12+i\pi n))$,
$\log\Delta_n\sim\mathrm{Unif}[\log10^{-3},\log10^{-1}]$. Stable
parameterization $\lambda=0.999\,e^{-e^\nu+i\theta}$; TM grid $M{=}4L$.

\paragraph{Protocol and statistics.}
Classification runs use a fixed $10\%$ train/validation split
(generator seed $2024$) and report test accuracy \emph{once}, at the
best-validation epoch. Controlled probes and byte-LM evaluations use
their separately described protocols. Main
results use $5$ seeds; seed top-ups extend earlier $2$--$3$-seed studies
to $5$ under identical recipes. Main classification TM-vs-raw comparisons are
\emph{paired by seed} (matched seeds share data order and
initialization draws); we report the mean paired delta with a
$10^4$-resample bootstrap $95\%$ CI, and mark significance when the CI
excludes zero. Effective rank is the spectral-entropy measure on the
truncated time-domain kernels. The main experiments used an NVIDIA H100 PCIe ($80$\,GB) under
Ubuntu~22.04 (Linux~5.15), with
PyTorch~2.11.0 (CUDA~12.8), NumPy~2.2.6, and SciPy~1.15.3; exact
pinned versions accompany the code release. The new Fashion-MNIST validation used two RTX~4090 GPUs with the
recipe above. The accompanying reference implementation contains the core TM construction
and main training entry points. Raw logs, trained checkpoints, and
all auxiliary measurement/figure scripts are not bundled. Byte-LM
results are illustrative single-seed measurements, not paired-seed
confidence-interval evidence. Dataset access and preprocessing are
described in the loaders and the protocols above.

\end{document}